\documentclass{article} % For LaTeX2e
\usepackage{iclr2027_conference,times}

\usepackage{amsmath,amsfonts,bm}

\def\eqref#1{equation~\ref{#1}}
\def\1{\bm{1}}

\DeclareMathAlphabet{\mathsfit}{\encodingdefault}{\sfdefault}{m}{sl}
\SetMathAlphabet{\mathsfit}{bold}{\encodingdefault}{\sfdefault}{bx}{n}

\usepackage{amsmath}
\usepackage{amssymb}
\usepackage{booktabs}
\usepackage{multirow}
\usepackage{graphicx}
\usepackage{hyperref}
\usepackage{url}
\usepackage{fvextra}
\usepackage{CJKutf8}
\usepackage{enumitem}

\title{DChord: Schema-Aware Speculative Decoding for Structured Generation}

\author{%
Yushan Huang$^{1*}$\quad Yixiao Teng$^{1*}$\quad Yun Li$^{1\dagger}$\quad
Lejing Zhang$^{2\ddagger}$\quad Tianyu Liu$^{3}$\quad Lin Xu$^{1}$\\
$^{1}$Huawei Technologies\\
$^{2}$Tsinghua University\\
$^{3}$University of Science and Technology of China\\
\texttt{\{huangyushan4, tengyixiao, liyun120, mumu.xu\}@huawei.com}\\
\quad\texttt{lj-zhang24@mails.tsinghua.edu.cn}\quad\texttt{tianyu\_liu@mail.ustc.edu.cn}
}
\iclrfinalcopy

\begin{document}

\maketitle

\begingroup
\renewcommand{\thefootnote}{\fnsymbol{footnote}}
\footnotetext[1]{These authors contributed equally to this work.}
\footnotetext[2]{Corresponding author; Project lead.}
\footnotetext[3]{This work is done when Lejing Zhang works as an intern in Huawei.}
\endgroup

\begin{abstract}
Agents and embodied systems increasingly rely on large language models to produce structured generation for information extraction, tool invocation, and action commands. 
Recurring workloads are widely applied in practical scenarios, where requests from the same task share predefined field names, field order, and serialization, while the model predicts short, input-dependent field values. 
Recent work has explored speculative decoding to accelerate these structured generation workloads.
However, these methods typically draft the complete serialized token sequence, 
allocating prediction positions to schema-determined structure and risking avoidable rejections on tokens that need not be predicted. 
We present DChord, a schema-aware speculative decoding framework with two components: PairDraft and PairCut. 
PairDraft predicts only field values and end markers, conditioned on the current decoding position through a decoding state encoder. 
A pair state machine tracks this position and injects schema-determined structure at the predicted boundaries to reconstruct the complete draft.
For concurrent serving, PairCut treats schema-determined structure as certain in its verification decisions, increasing acceptance length with negligible additional target latency.
We evaluate DChord on Qwen3.5-4B, Qwen3.6-35B-A3B, and Gemma4-12B across four schema-determined tasks, comparing against autoregressive decoding (AR) and four recent speculative decoding methods. 
At concurrency 16, DChord achieves up to $3.63\times$ throughput speedup over AR and up to $1.63\times$ the throughput of the strongest competing speculative method.
\end{abstract}

\section{Introduction}
\label{sec:introduction}

LLMs increasingly produce structured generation for agents and embodied systems, including schema-guided information extraction, tool calls, and action commands ~\citep{rombach2025deep,ding2026survey}. 
Among these applications, schema-determined structured generation tasks are widely used to provide predictable, machine-readable interfaces ~\citep{wang2026function,liu2024we}. 
Structured outputs in these workloads consist of several components: \textbf{field names, field values, delimiters, and other serialization symbols, arranged in a prescribed field order}~\citep{dagdelen2024structured}.
As these applications become more latency-sensitive, improving the efficiency of structured generation becomes increasingly important~\citep{dong2025xgrammar,geng2025jsonschemabench,li2023sparse,li2021boosting}.

Compared with autoregressive decoding (AR), speculative decoding provides a more efficient way: a lightweight drafter proposes multiple future tokens, and the target model verifies together in a single forward pass~\citep{chen2023speculative,li2025eagle3}.
Methods such as DFlash further use diffusion drafting to predict multiple tokens in parallel within a single forward pass~\citep{chen2026dflash}. 
However, general-purpose speculative decoding methods do not fully exploit the deterministic and reusable structure of these workloads: \textbf{requests within the same task share a predefined schema, while only short field values vary with the input}.
Specifically, deterministic schema tokens consume draft positions that could otherwise be used to predict input-dependent field values. 
Moreover, prediction errors on structure that is already determined by the schema can trigger target rejection and terminate the accepted prefix. 
Thus, speculative decoding wastes draft capacity on known structure and incurs avoidable rejections. 
This mismatch raises a natural question:

\emph{If the schema already determines the stable output structure, can the drafter focus on field values while the schema supplies the deterministic structure for batched target verification?}

To answer this question, we introduce DChord, a schema-aware speculative decoding framework for recurring structured generation workloads with stable schemas and short field values. 
It has two components, PairDraft and PairCut. 
PairDraft removes schema-determined structure from learned drafting and predicts only field values. 
By concentrating drafter prediction positions on input-dependent content, PairDraft allows the same prediction capacity to cover more field values.

Predicting values alone, however, introduces a new challenge: \emph{the drafter must know which field is currently being generated, and where each field value ends before the corresponding schema structure can be inserted.} 
To address this, PairDraft jointly predicts field values and their end markers, conditioned on schema information and the current decoding state. 
A pair state machine (PSM) tracks the current decoding state, which a decoding state encoder (DSE) encodes to condition the drafter. 
Based on the predicted end markers, the PSM injects the corresponding schema-keys to expand the compact predictions into a complete draft for batched target verification. 

However, PairDraft introduces a second challenge under concurrent serving: 
\emph{the expanded schema increases target verification queries and computational cost.}
Existing hardware-aware pruning controls this cost at token granularity~\citep{hu2026echo, liu2026dcut}, but does not account for where a cut falls relative to field value boundaries. 
DChord therefore introduces PairCut, which uses pair structure together with hardware execution characteristics to determine how much of the expanded draft should be verified. 
When additional verification queries incur negligible incremental latency, PairCut uses them to extend across schema-determined structure toward the next field value.

Our main contributions are:
\begin{itemize}[leftmargin=*, itemsep=2pt, topsep=2pt]

\item
We identify that, in recurring structured generation workloads, schema-determined structure is reusable across inputs, while only short field values depend on the input. 
Therefore, we apply this regularity to speculative decoding. 
Specifically, deterministic structure is separated from learned value prediction, thus drafter capacity is concentrated on content that must be inferred.

\item
We introduce DChord, a schema-aware speculative decoding framework comprising PairDraft and PairCut. 
In PairDraft, the PSM tracks the current decoding position, which the DSE encodes to condition the drafter. 
The drafter jointly predicts only field values and their end markers, and the PSM injects schema-determined structure at the predicted boundaries to reconstruct the complete draft. 
PairCut further controls the verification cost of expanded drafts by exploiting the difference between deterministic structure and uncertain field values. 
This increases average acceptance length with negligible additional target latency.

\item
We evaluate DChord on Qwen3.5-4B, Qwen3.6-35B-A3B, and Gemma4-12B across four diverse multimodal and text-only schema-determined workloads. 
At concurrency 16, DChord delivers up to $3.63\times$ the throughput of AR and $1.63\times$ that of the strongest speculative method.

\end{itemize}
\section{Motivation}
\label{sec:motivation}

To characterize the mismatch between conventional speculative decoding and schema-determined structured generation, we examine how token-level drafting and verification allocate computation between schema-determined structure and input-dependent field values using Qwen3.5-4B model.

\begin{figure*}[t]
\vspace{-0.5em}
  \centering
  \begin{minipage}{0.45\textwidth}
    \centering
    \includegraphics[width=\linewidth]{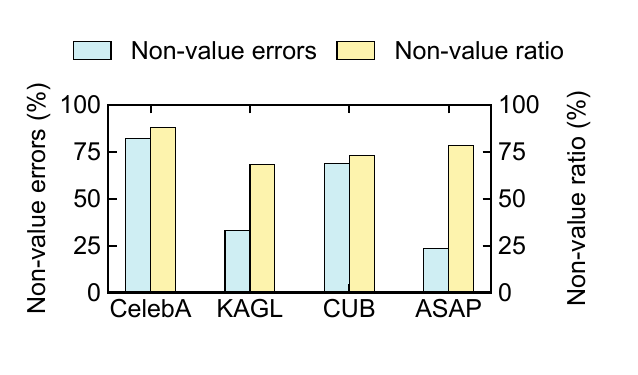}
    \vspace{-0.5em}
    \textbf{(a) Non-value output and rejection rate.}
  \end{minipage}
  \begin{minipage}{0.45\textwidth}
    \centering
    \includegraphics[width=\linewidth]{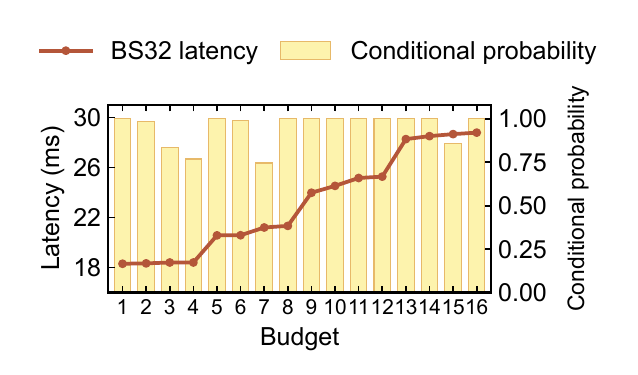}
    \vspace{-0.5em}
    \textbf{(b) DFlash budget profile at BS32.}
  \end{minipage}
    \caption{
    Motivation for DChord.
    (a) DFlash’s first rejections occur during verification across four datasets.
    (b) DFlash’s position-wise conditional acceptance probability and target verification latency at batch size 32.
    }
  \label{fig:motivation}
  \vspace{-10pt}
\end{figure*}

\paragraph{Token-level drafting wastes capacity on determined structure.}
We analyze where the first rejection occurs in DFlash drafts under schema constraints~\citep{chen2026dflash}. 
As shown in Figure~\ref{fig:motivation}(a), schema-determined non-value tokens average 76.97\% of output, yet the first rejection falls there in up to 82.04\% of rejection-containing rounds.
Because speculative decoding commits only a contiguous accepted prefix~\citep{leviathan2023speculative}, these rejections can block subsequent field values. 
Thus, token-level drafting both spends prediction capacity on determined structure and introduces avoidable rejection, motivating direct schema injection and value-focused drafting.

\paragraph{Token-level pruning overlooks structural progress.}
Figure~\ref{fig:motivation}(b) measures DFlash’s position-wise conditional acceptance probability and target verification latency on the CUB dataset at batch size 32. 
Conditional acceptance is lower at field value positions and higher at schema-determined key positions. 
Yet increasing the verification budget from 1 to 4 or from 9 to 12 incurs only a modest increase in latency.
This motivates using a small increase in verification budget to retain more high-confidence key positions, and extend the accepted prefix toward subsequent values without appreciably increasing target latency.

\section{Preliminaries}
\label{sec:preliminaries}

\paragraph{Schema-determined structured generation.}
We consider a collection of recurring tasks, each associated with a predefined schema that is shared across its training and evaluation inputs. Within each task, the schema determines field names, field order, and serialization, while field values depend on the input. Field values are short in the workloads considered here, but their token lengths can vary across inputs. PairDraft predicts their boundaries jointly with their content.

Given an input $x$ and a deterministic schema $S$, the schema determines the serialization structure, while field values are inferred from $x$. 
We organize the serialized output field by field into \emph{pairs}, each consisting of an input-dependent \emph{schema-value} and its associated \emph{schema-key}. 
Schema-keys include field names and schema-determined serialization tokens such as braces, quotation marks, colons, and commas. 
The final pair includes remaining structure.

For example, in \texttt{\{"color":"dark blue","in\_stock":true\}}, \texttt{dark blue} and \texttt{true} are schema-values, while all remaining content is schema-key. 
Token boundaries follow the target model's tokenizer: if a token merges schema-key content with value-dependent content, we classify the entire token as a schema-value because its realization depends on the field value.

\paragraph{Speculative decoding and block-diffusion drafting.}
Speculative decoding uses a lightweight drafter to propose multiple candidate tokens for batched verification by the target model~\citep{chen2023speculative}. 
Let $h$ denote the committed output prefix and its final token the current \emph{anchor}. 
In each speculative round, the target verifies the draft in one forward pass and commits the longest contiguous accepted prefix. 
A rejection produces a target-generated correction token, while full acceptance permits an additional bonus token.

We denote by \(\tau\) the \emph{acceptance length}, defined as the average number of newly committed final-output tokens per speculative round, including the accepted prefix and the target-generated correction or bonus token. 
Under the same definition, DChord's accepted prefix may contain both predicted schema-values and injected schema-keys.

We use \emph{token-level drafting} to refer to drafting in which prediction positions correspond to positions in the full serialized output, covering both schema-key and schema-value tokens ($e.g.$, DFlash \mbox{\citep{chen2026dflash}}). 
DFlash predicts such positions with a block-diffusion drafter. 
DChord adopts the same drafting backbone but replaces the token-level representation with the schema-aware representation introduced in Section~\ref{sec:method}.

\paragraph{Draft length.}
For request $i$, we use $d_i$ to denote the number of target-model tokens in the complete draft available for speculative verification. In conventional token-level speculative decoding, this corresponds directly to the drafter's token-level proposal. 
In DChord, the draft is constructed after schema expansion and therefore contains both predicted schema-value tokens and injected schema-key tokens, while end markers are excluded, as detailed in Section~\ref{sec:pairdraft}.

\paragraph{Verification width.}
We use $W$ to denote the maximum number of target verification queries per request in one round, including one position for a target-generated correction or bonus token. For a complete draft of length $d_i$, the selected draft width $w_i$ satisfies $0\leq w_i\leq\min\{d_i,W-1\}$. The target verifies the first $w_i$ draft tokens and uses the remaining query position for correction or bonus generation.
\begin{figure*}[t]
\centering
\includegraphics[width=0.85 \textwidth]{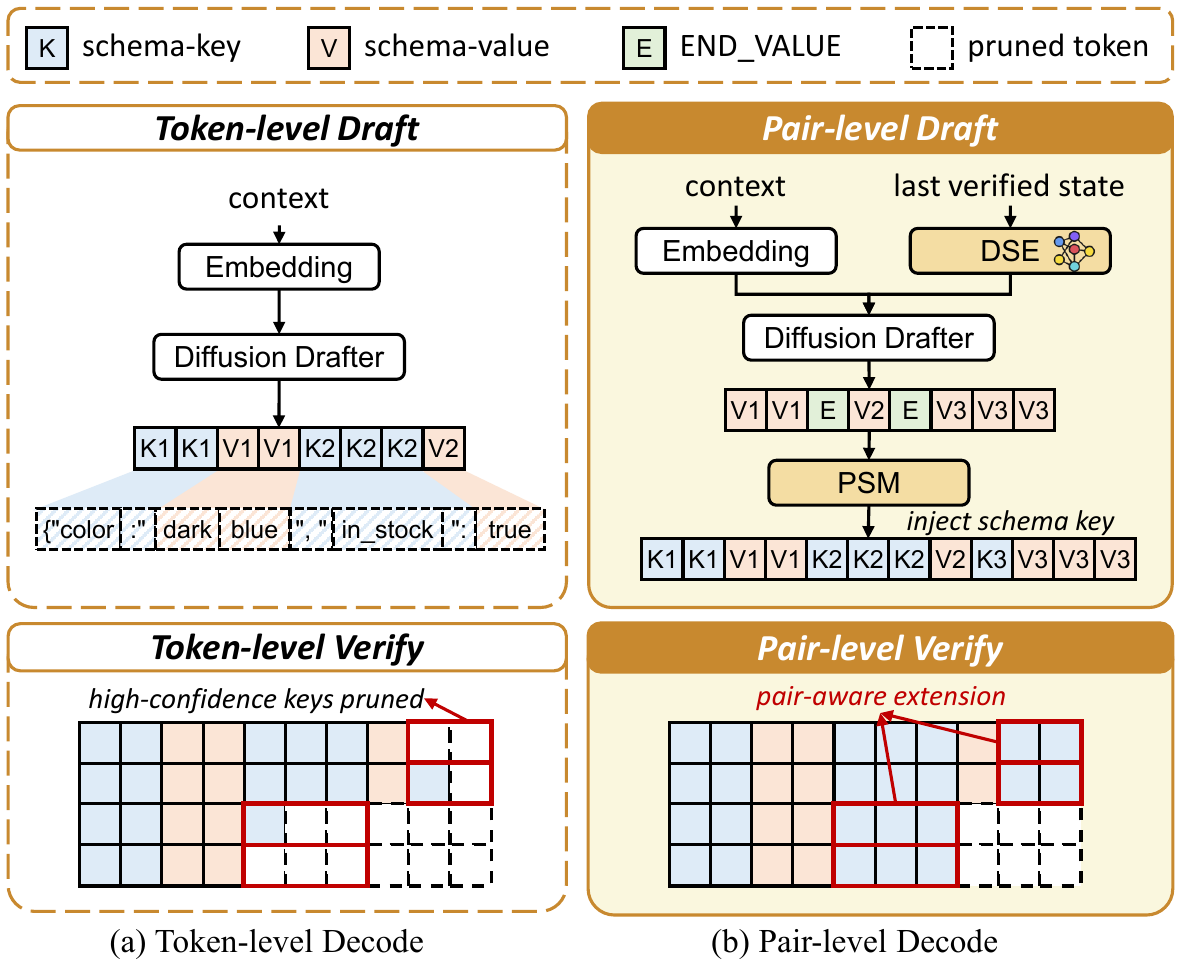}
\vspace{-0.8em}
\caption{
Overview of DChord for schema-determined structured generation.
(a) Conventional token-level decoding drafts schema-keys and schema-values
uniformly and prunes verification at token granularity.
(b) PairDraft predicts only schema-values and their end markers. 
The PSM tracks the current decoding state, which the DSE encodes to condition the drafter. 
The PSM then uses the predicted end markers to inject schema-keys and reconstruct the complete draft.
PairCut (pair-level verification) uses pair structure to extend verification across injected schema-keys toward the next field value, increasing acceptance length with negligible additional target latency.
}
\label{fig:overview}
\vspace{-10pt}
\end{figure*}

\section{Method}
\label{sec:method}

Figure~\ref{fig:overview} provides an overview of DChord. 
We first describe PairDraft, including the pair state machine, decoding state encoder, drafting, and training, then introduce PairCut.

\subsection{PairDraft}
\label{sec:pairdraft}

\paragraph{Pair State Machine (PSM).}
Since PairDraft no longer predicts schema-keys, PSM explicitly manages schema structure and per-request generation state. 
It has two main responsibilities: storing the schema information of the deterministic target workload set, and tracking and updating each request's decoding state to support schema-key injection and draft expansion.

For each workload, PSM parses its schema and stores the structural information according to the canonical field order, including the ordered pairs, tokenizer-resolved schema-key content, and schema-value types. 
This schema information is reused during both training and inference. 
After PairDraft predicts schema-values and their ending boundaries, PSM injects the corresponding schema-key content according to the pair structure, constructing the complete draft.

For each request, PSM maintains an independent cursor that records the current pair, the anchor's position type (schema-key or schema-value), and the number of committed tokens in the current schema-value. 
For example, suppose the committed output ends after the schema-value token \texttt{dark} in the \texttt{color} field. 
If \texttt{dark} is one token, the cursor is inside the schema-value of pair 0 at offset 1. 
The pair index, token offset, and anchor type jointly form the decoding state supplied to DSE. 
After target verification, PSM updates the cursor according to the committed accepted prefix and the target-generated correction or bonus token. 
Rejected draft suffixes do not advance the request state.

\paragraph{Decoding State Encoder (DSE).}
DSE converts the state information maintained by PSM into a state vector for the drafter. 
At decoding round \(t\), DSE receives the current pair index $j_t$ for the current request, the number of committed tokens in the current schema-value \(o_t\), and the anchor's position type \(a_t\), and constructs state features:
\vspace{-0.2em}
\begin{equation}
    r_t=\operatorname{StateFeatures}(j_t,o_t,a_t),
    \qquad z_t=W_{\mathrm{state}}r_t.
    \label{eq:decoding_state_encoding}
\end{equation}
\vspace{-2em}

Here, \(\operatorname{StateFeatures}\) denotes deterministic state-feature construction, \(W_{\mathrm{state}}\) is a trainable linear projection, and \(z_t\) has the same dimensionality as the drafter's hidden representations.

\paragraph{Pair-level drafting.}
PairDraft adopts a diffusion-based drafter and predicts a compressed sequence of schema-values and end markers:
\vspace{-0.2em}
\begin{equation}
    u=s_0\oplus e\oplus s_1\oplus e\oplus\cdots,
    \label{eq:pairdraft_sequence}
\end{equation}
\vspace{-2em}

where $s_j$ denotes the schema-value token sequence of pair $j$, and $e=\langle\mathrm{END\_VALUE}\rangle$ is an additional class in the drafter's output space.

The drafter conditions on target-model context features and the DSE state. 
Target context features derived from the prompt and committed prefix provide the input and schema semantics, while DSE encodes decoding states. 
At each decoding round, the DSE state vector is added to the mask embeddings. Conditioned on these representations, the anchor, and target context features, the drafter predicts schema-values and end markers in parallel in a single forward pass.

PSM uses predicted end markers to insert schema-keys and removes the markers before verification. 
The target still checks any token that would close a value. 
On rejection, it commits a correction and discards the remaining draft, including any later injected keys. 
On full acceptance, it emits a bonus token. 
PSM updates its state only from committed tokens.
DChord preserves the distribution of autoregressive decoding with the same target model, schema constraints, key emission rules, and sampling settings. 
Schema-determined keys can be accepted directly once their field is reached. 
Value and boundary positions use target argmax matching for greedy decoding and speculative rejection sampling for stochastic decoding. 
Appendix~\ref{app:verification_correctness} gives the verification rules and proves distribution preservation.

\paragraph{Pair-level training.}
DChord constructs its training supervision through self-distillation from a frozen target model. 
For each training sample, PSM injects the schema-key content according to the corresponding schema information, while the frozen target generates schema-values in the complete serialized context, producing a full teacher output. 
We then add an $\langle\mathrm{END\_VALUE}\rangle$ boundary target to each schema-value, yielding the schema-value and end marker prediction targets represented by Eq.~\ref{eq:pairdraft_sequence}. 
The complete teacher output, including both schema-key and schema-value content, is retained throughout training to provide the original serialized context. 
Schema-key positions are not used as drafter prediction targets and are excluded from the loss through a supervision mask.

We sample anchor positions from the complete teacher outputs during training, an anchor may lie in either a schema-key or a schema-value. 
For each anchor, PSM recovers the current pair, the decoding progress within the current schema-value, and the anchor position type, from which DSE constructs the same decoding state representation used at inference time. 
The drafter accesses only the target context features available at that anchor and learns to predict the subsequent schema-value tokens and end markers in parallel.

We optimize the drafter with cross-entropy loss over valid value-and-boundary prediction positions, assigning equal weight to schema-value tokens and end markers. The drafter, DSE, and end marker output parameters are jointly optimized, while the target model remains frozen.

\subsection{PairCut}
\label{sec:paircut}
Under high concurrency, PairCut prunes the drafts expanded by PairDraft to control target verification cost.
It first selects baseline verification widths $\mathbf{w}^0$ using draft confidence scores and a profiled hardware cost curve.
Including one correction or bonus query per request gives the logical query count $Q_0=\sum_{i=1}^{N}(w_i^0+1)$. 
Measured target latency grows in steps with the query count, so a small increase beyond $Q_0$ can incur little additional time. 
Let $Q_G$ denote the upper query count of the cost step selected at $Q_0$, and let $B_{extra}=Q_G-Q_0$ be the additional budget PairCut may consider. 
PairCut uses this budget to choose which request prefixes to extend while preserving baseline width.

The expected number of accepted draft tokens is the sum of the probabilities that the accepted prefix reaches each position. 
PairCut estimates how likely verification is to reach position $w$ by computing a schema-aware confidence score $s_i(w)=\prod_{j=1}^{w}p_{i,j}$ for request $i$.
Each learned prediction contributes its drafter confidence $p_{i,j}$ at its first occurrence. 
Injected positions receive $p_{i,j}=1$, so they leave the score unchanged.
Appendix~\ref{app:paircut_rationale} explains this approximation.
PairCut uses these schema-aware scores to rank two possible extensions of each prefix.
From width $w_i$, a \emph{value tail} extends to the last learned token of the next value, while a \emph{fixed bridge} covers the longest contiguous span of injected keys or syntax immediately following the cut that fits the remaining budget.
The value-tail endpoint excludes any following boundary-testing token, which may occupy the target bonus position. 
An endpoint $ep$ is feasible when $w_i<ep\leq L_i=\min\{d_i,W-1\}$ and $ep-w_i\leq B_{\mathrm{rem}}$, the remaining capacity.

For each feasible extension, let $G_i(ep\mid w_i)$ sum the schema-aware confidence scores at the first occurrence of each newly retained distinct learned prediction, and let $R_i(ep\mid w_i)=s_i(ep)/s_i(w_i)$ denote the conditional prefix score (zero for an invalid prefix). 
A value tail is scored by its learned gain per extra query, adjusted by conditional prefix reach. A fixed bridge adds no learned predictions and is scored by conditional prefix reach alone.
\begin{equation}
U_i(ep)=\begin{cases}
R_i(ep\mid w_i)G_i(ep\mid w_i)/(ep-w_i), & \text{value tail},\\
R_i(ep\mid w_i), & \text{fixed bridge}.
\end{cases}
\label{eq:paircut_candidate_score}
\end{equation}
A value-tail candidate requires positive learned gain and conditional prefix score. 
Both types compete in the same ranking, even when the value tail is feasible. 
PairCut greedily selects the extension with the highest utility $U_i(ep)$, breaks ties by lower query cost and then request order, and repeats until no candidate remains.
The final widths satisfy $w_i^0\leq w_i\leq L_i$ and $\sum_i(w_i-w_i^0)\leq B_{extra}$. Unused capacity may remain. 
We set $W$ using representative requests from the target workload set and keep it fixed during serving.

\section{Experiments}
\label{sec:experiments}

\begin{table*}[t]
\centering
\caption{Aggregate throughput speedup over autoregressive decoding and average acceptance length ($\tau$) under continuous batching at concurrency $C=16$, using 512 requests per dataset. Throughput speedup is normalized to AR under the same model, temperature, and dataset. Parenthesized values denote the speculative verification width. AVG is the unweighted arithmetic mean across the four datasets.
}
\label{tab:concurrency16}
\scriptsize
\setlength{\tabcolsep}{2pt}
\begin{tabular}{cllrrrrrrrrrr}
\toprule
 & Model & Method & \multicolumn{2}{c}{CelebA} & \multicolumn{2}{c}{KAGL} & \multicolumn{2}{c}{CUB} & \multicolumn{2}{c}{ASAP} & \multicolumn{2}{c}{AVG} \\
\cmidrule(lr){4-5}\cmidrule(lr){6-7}\cmidrule(lr){8-9}\cmidrule(lr){10-11}\cmidrule(lr){12-13}
& & & Speedup & $\tau$ & Speedup & $\tau$ & Speedup & $\tau$ & Speedup & $\tau$ & Speedup & $\tau$ \\
\midrule
\multirow{11}{*}{$T=0$} & Qwen3.5-4B & MTP (8) & 2.85$\times$ & 6.348 & 1.44$\times$ & 5.011 & 2.14$\times$ & 5.359 & 2.06$\times$ & 6.366 & 2.12$\times$ & 5.771 \\
 &  & DFlash (16) & 2.39$\times$ & 8.439 & 1.27$\times$ & 6.403 & 2.19$\times$ & 8.168 & 2.31$\times$ & 11.579 & 2.04$\times$ & 8.647 \\
 &  & \textbf{DChord} & \textbf{3.63$\times$} & \textbf{15.289} & \textbf{1.53$\times$} & \textbf{11.078} & \textbf{2.98$\times$} & \textbf{14.958} & \textbf{2.60$\times$} & \textbf{14.304} & \textbf{2.69$\times$} & \textbf{13.907} \\
\cmidrule(lr){2-13}
 & Qwen3.6-35B-A3B & MTP (8) & 1.83$\times$ & 7.118 & 0.92$\times$ & 4.813 & 1.33$\times$ & 5.711 & 2.04$\times$ & 7.006 & 1.53$\times$ & 6.162 \\
 &  & DFlash (16) & 1.57$\times$ & 10.377 & 0.85$\times$ & 5.099 & 1.47$\times$ & 8.699 & 2.05$\times$ & 12.433 & 1.48$\times$ & 9.152 \\
 &  & \textbf{DChord} & \textbf{2.38$\times$} & \textbf{15.359} & \textbf{1.50$\times$} & \textbf{11.105} & \textbf{1.99$\times$} & \textbf{14.107} & \textbf{2.40$\times$} & \textbf{14.448} & \textbf{2.07$\times$} & \textbf{13.755} \\
\cmidrule(lr){2-13}
 & Gemma4-12B & EAGLE3 (8) & 2.44$\times$ & 6.461 & 1.33$\times$ & 4.224 & 1.96$\times$ & 4.853 & 1.99$\times$ & 6.630 & 1.93$\times$ & 5.542 \\
 &  & DFlash (8) & 2.53$\times$ & 6.355 & 1.39$\times$ & 3.980 & 1.88$\times$ & 4.258 & 2.10$\times$ & 6.665 & 1.98$\times$ & 5.314 \\
 &  & DSpark (8) & 2.78$\times$ & 6.953 & 1.53$\times$ & 5.386 & 2.21$\times$ & 5.161 & 2.20$\times$ & 6.960 & 2.18$\times$ & 6.115 \\
 &  & DFlash (16) & 2.51$\times$ & 7.233 & 1.35$\times$ & 4.005 & 1.80$\times$ & 4.348 & 2.06$\times$ & 8.102 & 1.93$\times$ & 5.922 \\
 &  & \textbf{DChord} & \textbf{3.27$\times$} & \textbf{15.506} & \textbf{1.57$\times$} & \textbf{12.555} & \textbf{2.94$\times$} & \textbf{13.604} & \textbf{2.39$\times$} & \textbf{14.640} & \textbf{2.54$\times$} & \textbf{14.076} \\
\midrule
\multirow{11}{*}{$T=1$} & Qwen3.5-4B & MTP (8) & 2.82$\times$ & 6.281 & 1.41$\times$ & 4.829 & 1.83$\times$ & 4.573 & 1.77$\times$ & 6.079 & 1.96$\times$ & 5.441 \\
 &  & DFlash (16) & 2.32$\times$ & 8.401 & 1.31$\times$ & 6.277 & 1.70$\times$ & 5.982 & 2.25$\times$ & 10.972 & 1.89$\times$ & 7.908 \\
 &  & \textbf{DChord} & \textbf{3.51$\times$} & \textbf{14.870} & \textbf{1.51$\times$} & \textbf{8.569} & \textbf{2.31$\times$} & \textbf{10.920} & \textbf{2.43$\times$} & \textbf{12.882} & \textbf{2.44$\times$} & \textbf{11.810} \\
\cmidrule(lr){2-13}
 & Qwen3.6-35B-A3B & MTP (8) & 1.97$\times$ & 6.961 & 1.17$\times$ & 5.383 & 1.37$\times$ & 5.464 & 1.95$\times$ & 6.836 & 1.62$\times$ & 6.161 \\
 &  & DFlash (16) & 1.71$\times$ & 10.253 & 1.00$\times$ & 6.022 & 1.44$\times$ & 7.557 & 1.98$\times$ & 12.112 & 1.53$\times$ & 8.986 \\
 &  & \textbf{DChord} & \textbf{2.29$\times$} & \textbf{14.846} & \textbf{1.33$\times$} & \textbf{8.515} & \textbf{1.85$\times$} & \textbf{12.000} & \textbf{2.11$\times$} & \textbf{13.520} & \textbf{1.89$\times$} & \textbf{12.220} \\
\cmidrule(lr){2-13}
 & Gemma4-12B & EAGLE3 (8) & 2.44$\times$ & 6.467 & 1.29$\times$ & 4.320 & 1.95$\times$ & 4.711 & 1.97$\times$ & 6.607 & 1.91$\times$ & 5.526 \\
 &  & DFlash (8) & 2.51$\times$ & 6.372 & 1.34$\times$ & 4.026 & 1.86$\times$ & 4.097 & 2.05$\times$ & 6.649 & 1.94$\times$ & 5.286 \\
 &  & DSpark (8) & 2.75$\times$ & 6.952 & 1.48$\times$ & 5.505 & 2.23$\times$ & 5.022 & 2.15$\times$ & 6.937 & 2.15$\times$ & 6.104 \\
 &  & DFlash (16) & 2.51$\times$ & 7.258 & 1.31$\times$ & 4.039 & 1.76$\times$ & 4.178 & 2.01$\times$ & 8.070 & 1.90$\times$ & 5.886 \\
 &  & \textbf{DChord} & \textbf{3.25$\times$} & \textbf{15.424} & \textbf{1.52$\times$} & \textbf{12.775} & \textbf{2.81$\times$} & \textbf{12.293} & \textbf{2.32$\times$} & \textbf{14.497} & \textbf{2.47$\times$} & \textbf{13.747} \\
\bottomrule
\end{tabular}
\vspace{-2em}
\end{table*}

\paragraph{Models and evaluation.}
We evaluate Qwen3.5-4B~\citep{qwen2026qwen35}, Qwen3.6-35B-A3B~\citep{qwen2026qwen36}, and Gemma4-12B~\citep{google2026gemma4} under greedy decoding ($T=0$) and stochastic sampling ($T=1$).
Single-request experiments report mean acceptance length $\tau$ and decoding speedup over AR based on mean time per output token (TPOT), while concurrent serving experiments report aggregate output throughput.

\paragraph{Datasets.}
We use four schema-determined tasks: 40 Boolean attributes on CelebA~\citep{liu2015celeba}, 7 product attributes on KAGL~\citep{marqo2024kagl}, 28 bird attributes on CUB~\citep{wah2011cub}, and 18 aspect-level sentiment labels on ASAP~\citep{bu2021asap}. 
Each dataset uses its own prompt comprising task instructions and a fixed one-shot example. More details in Appendix~\ref{app:experimental_details}. 

\paragraph{Implementation.}

Experiments run on two GPUs with 80GB of memory and around 19.5 TFLOPS and vLLM 0.27.0.
For each target model, a single DChord drafter is initialized from the corresponding open-source DFlash checkpoint and jointly trained on the training splits of the four datasets, with the target model frozen. 
Evaluation uses held-out inputs disjoint from the training and validation splits, with each task’s schema unchanged across splits.

\paragraph{Baselines.}
We compare DChord with AR, MTP~\citep{qwen2026qwen35,qwen2026qwen36}, EAGLE3~\citep{li2025eagle3}, DFlash~\citep{chen2026dflash}, and DSpark~\citep{cheng2026dspark}, using publicly available checkpoints compatible with each target model. 
In Table~\ref{tab:concurrency16}, parenthesized values indicate the total per-request verification width, including one position for a target-generated correction or bonus token.
For MTP, we use $(8)$, which achieves the best end-to-end decoding speed among the settings we evaluated. 
For the other methods, we use the default configurations recommended by their released checkpoints. 
All methods are evaluated under identical schema constraints to ensure comparable, format-valid outputs.
Further experimental details are provided in Appendix~\ref{app:experimental_details}.

\subsection{Main Results}
\label{sec:main_results}

\paragraph{Concurrent serving at concurrency 16.}
Table~\ref{tab:concurrency16} reports aggregate throughput speedup over AR and average acceptance length $\tau$ at concurrency \(C=\) 16 across three target models, four datasets, and both sampling temperatures. DChord achieves both the highest throughput and the longest average acceptance length in all 24 model--dataset--temperature combinations. 
At $T=0$, its average throughput speedups over AR are \textbf{2.69$\times$}, \textbf{2.07$\times$}, and \textbf{2.54$\times$} on Qwen3.5-4B, Qwen3.6-35B-A3B, and Gemma4-12B, respectively. 
Compared with the strongest speculative baseline for each model, DChord further improves average throughput by \textbf{1.17--1.35$\times$} and average acceptance length by \textbf{1.50--2.30$\times$}. 
The same advantage persists at $T=1$, where the corresponding improvements are \textbf{1.15--1.24$\times$} in throughput and \textbf{1.36--2.25$\times$} in acceptance length.
These gains show that DChord's longer acceptance length translates into higher serving throughput at \(C=16\). By concentrating drafter positions on schema-values and injecting schema-keys during proposal assembly, DChord advances more output per target verification step while eliminating prediction errors at schema-key positions.

\begin{figure*}[t]
\centering
\includegraphics[width=0.9\textwidth]{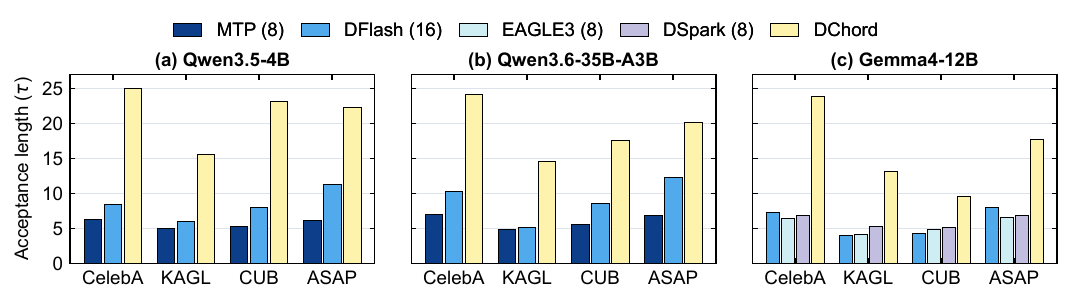}
\vspace{-1.3em}
\caption{Average acceptance length $\tau$ under single-request greedy decoding across three target models and four datasets.
AR is omitted since it does not use speculative drafts. Higher is better.}
\label{fig:acceptance_by_model}
\par\medskip
\includegraphics[width=0.9\textwidth]{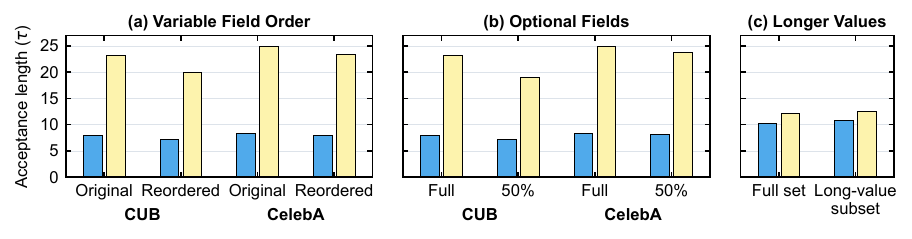}
\vspace{-1.3em}
\caption{Acceptance length under field reordering, field selection, and longer values. Colors follow the legend above. (a) and (b) compare open-source DFlash (16), while (c) compares task-fine-tuned DFlash (16).}
\label{fig:schema_generalization}
\end{figure*}

\paragraph{Single-request performance.}
Figure~\ref{fig:acceptance_by_model} shows that DChord achieves the longest acceptance length in all configurations. 
For each dataset, we divide DChord's mean acceptance length by the highest mean acceptance length among competing speculative methods. 
Averaging these ratios across the four datasets gives $2.59\times$, $2.21\times$, and $2.45\times$ for Qwen3.5-4B, Qwen3.6-35B-A3B, and Gemma4-12B, respectively.
Using the single-request greedy decoding results in Appendix Table~\ref{tab:single} ($T=0$), we divide the lowest competing speculative TPOT on each dataset by DChord's TPOT and average the four ratios. The resulting speedups are $1.97\times$, $2.08\times$, and $1.50\times$, respectively.

\begin{figure*}[t]
\centering
\begin{minipage}[t]{0.48\textwidth}
    \vspace{0pt}\centering
    \includegraphics[width=\linewidth]{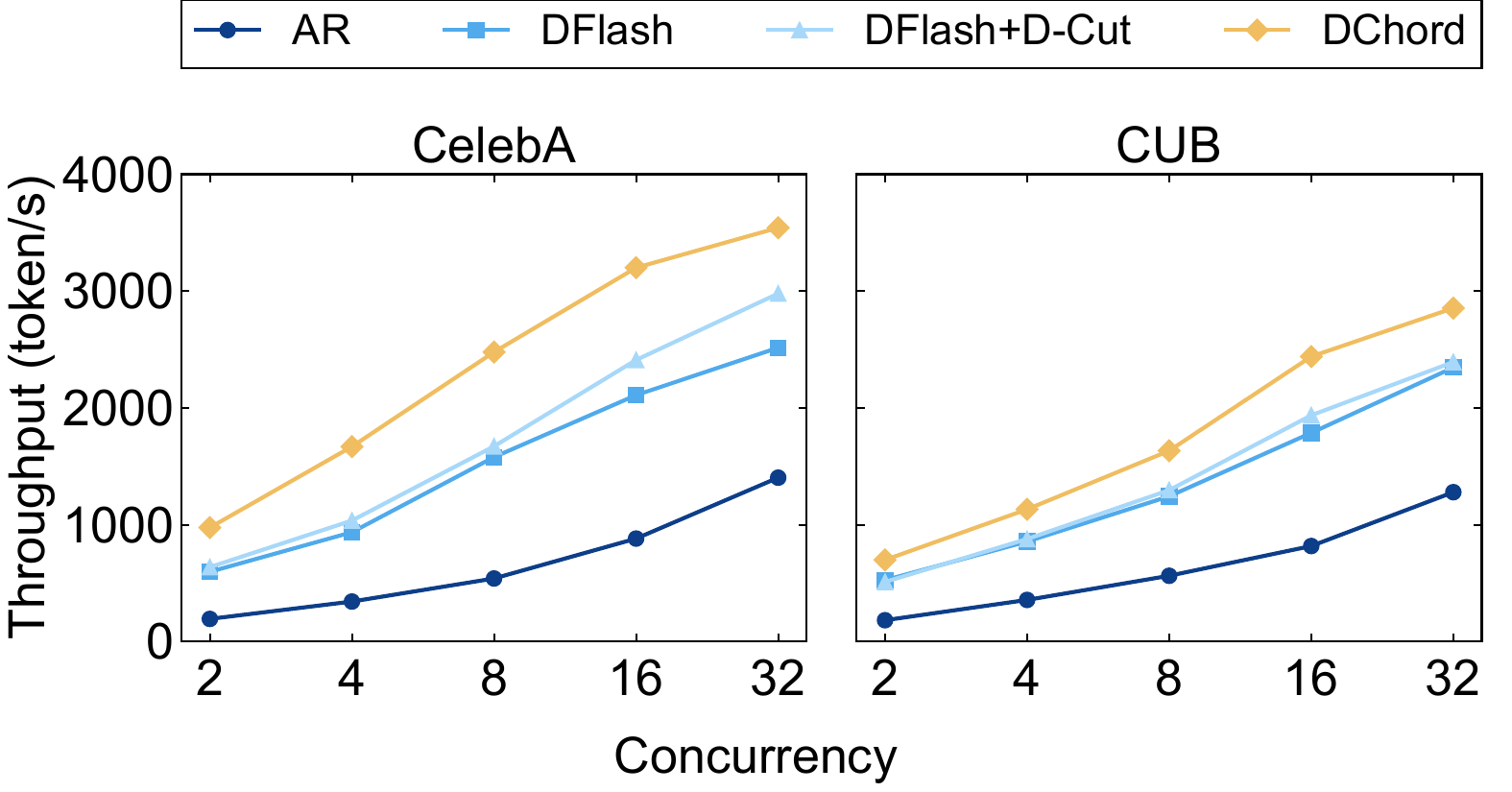}
    \vspace{-2em}
    \caption{Scaling with concurrency.}
    \label{fig:throughput}
\end{minipage}\hfill
\begin{minipage}[t]{0.28\textwidth}
    \vspace{0pt}\centering
    \includegraphics[width=\linewidth]{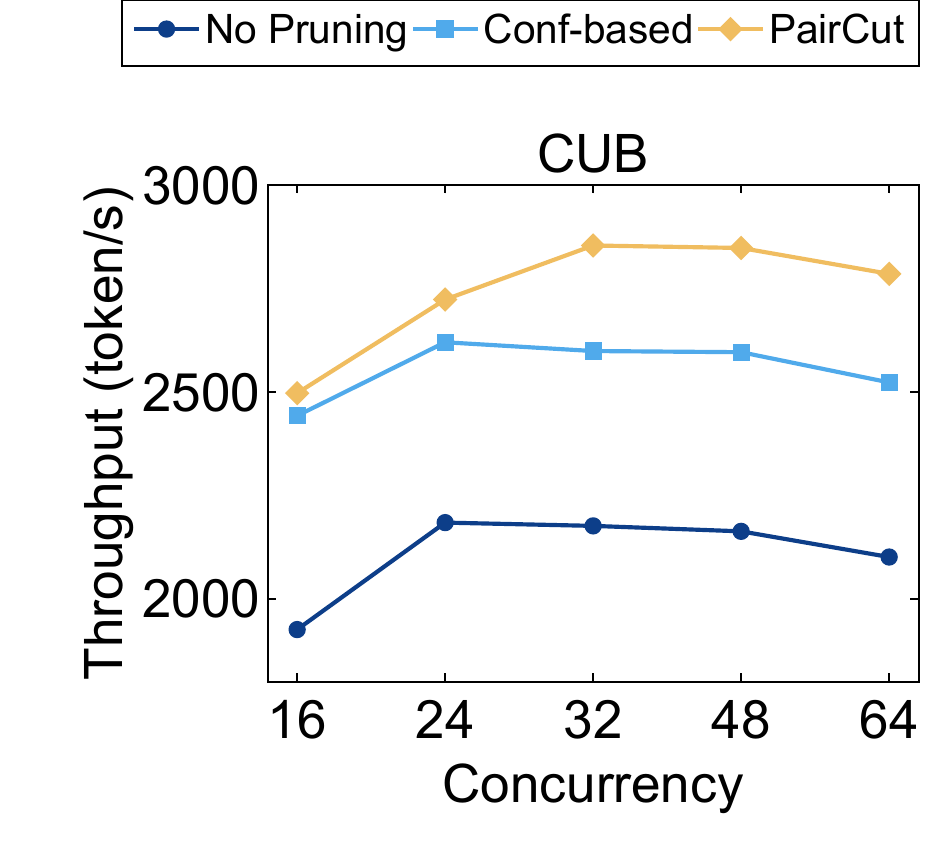}
    \vspace{-2em}
    \caption{PairCut ablation.}
    \label{fig:paircut_sft_ablation}
\end{minipage}\hfill
\begin{minipage}[t]{0.22\textwidth}
    \vspace{5pt}\centering
    \expandafter\def\csname @captype\endcsname{table}
    \caption{Acceptance on an unseen schema.}
    \vspace{0.5em}
    \label{tab:unseen_schema}
    {\scriptsize
    \setlength{\tabcolsep}{1pt}
    \begin{tabular}{@{}lr@{}}
    \toprule
    Method & $\tau$ \\
    \midrule
    DFlash (16) & 5.911 \\
    DChord & 4.281 \\
    \midrule
    DFlash-SFT (16) & 9.765 \\
    DChord-SFT (16) & 11.766 \\
    DChord-SFT & \textbf{16.795} \\
    \bottomrule
    \end{tabular}}
\end{minipage}
\end{figure*}

\paragraph{Scaling with concurrency.}
We evaluate aggregate output throughput on CelebA and CUB at request concurrency levels $C\in\{2,4,8,16,32\}$, using the same setup described above.
Figure~\ref{fig:throughput} compares DChord with AR, DFlash, and DFlash+D-Cut, which applies adaptive verification pruning to DFlash.

Throughput increases with concurrency for all methods. 
DFlash+D-Cut outperforms DFlash at nine of the ten dataset--concurrency combinations.
DChord achieves the highest throughput at every evaluated concurrency level on both datasets.
It achieves \textbf{2.53--5.04$\times$} the throughput of AR on CelebA and \textbf{2.23--3.83$\times$} on CUB.
PairDraft concentrates prediction on schema-values, while PairCut retains more of the expanded proposal for verification. 
We isolate PairCut's contribution in Section~\ref{sec:ablations}.

\begin{table*}[t]
\centering
\caption{Average acceptance length on Qwen3.5-4B under single-request greedy decoding.}
\label{tab:pairdraft_ablation}
\scriptsize
\setlength{\tabcolsep}{4pt}
\begin{tabular}{lrrrrrrr}
\toprule
Dataset & DFlash (16) & DFlash-SFT (16) & \shortstack{Pair-Schema-Aware\\DFlash (16)} & \shortstack{Schema-Aware\\DFlash (16)} & \shortstack{Schema-Aware\\DFlash-SFT (16)} & DChord (16) & DChord \\
\midrule
CelebA & 8.442 & 14.213 & 8.100 & 12.983 & 14.886 & 15.256 & \textbf{24.999} \\
KAGL   & 6.101 & 8.007 & 3.806 & 7.925 & 9.056 & 11.112 & \textbf{15.613} \\
CUB    & 8.056 & 12.335 & 5.387 & 9.488 & 12.667 & 14.880 & \textbf{23.141} \\
ASAP   & 11.334 & 11.938 & 8.583 & 12.539 & 12.976 & 14.175 & \textbf{22.378} \\
AVG    & 8.483 & 11.623 & 6.469 & 10.734 & 12.396 & 13.856 & \textbf{21.533} \\
\bottomrule
\vspace{-2em}
\end{tabular}
\end{table*}

\subsection{Generalization Across Schemas}
\label{sec:generalization}

We evaluate DChord's generalization in four settings.
We examine variable field orders and optional fields without additional fine-tuning, followed by longer values on HotpotQA~\citep{yang-etal-2018-hotpotqa} and adaptation to an unseen schema on Memotion~\citep{jin-etal-2024-mm}. 
Appendix~\ref{app:generalization_datasets} details the additional datasets and fine-tuning settings. 
Figure~\ref{fig:schema_generalization} reports the first three settings, and Table~\ref{tab:unseen_schema} reports the last. 
All experiments measure mean acceptance length on Qwen3.5-4B under single-request greedy decoding.

\paragraph{Variable field orders.} 
On CUB and CelebA, we randomly select half of the fields and shuffle their order. 
We update the task instructions and one-shot example to specify the new order and register the same order in the PSM, keeping the drafter weights fixed. 
On the reordered schemas, DChord achieves mean acceptance lengths of 20.056 on CUB and 23.346 on CelebA, compared with 7.197 and 8.005 for DFlash (16), respectively.

\paragraph{Optional fields.} 
We evaluate field subsets specified before decoding. 
On CUB and CelebA, we randomly retain half of the fields while preserving their relative order. 
We update the prompt and register the reduced schema in the PSM without further fine-tuning.
On the reduced schemas, DChord achieves $2.65$--$2.88\times$ the mean acceptance length of DFlash (16).

\paragraph{Longer values.} 
We use HotpotQA to test whether DChord retains its advantage on longer values. 
The long-value subset consists of the 15 out of 128 evaluation examples with at least one value longer than 15 tokens. 
DChord-SFT commits 2.089 more tokens per round than DFlash-SFT (16) on the full set and 1.641 more on the long-value subset. 
The smaller gain on the long-value subset is consistent with PairDraft’s design. 
When a drafting round stays within a single value, DChord drafts consecutive value tokens as DFlash does. 
Longer values therefore leave fewer opportunities to benefit from schema-key injection.
However, DChord still gains from injecting schema keys when a draft crosses a field boundary.

\paragraph{Unseen schema.}
We use Memotion~\citep{jin-etal-2024-mm} to evaluate adaptation to a previously unseen schema.
Before fine-tuning, DChord achieves a shorter mean acceptance length than DFlash. 
After both drafters are fine-tuned on the same 4,000 examples, DChord-SFT outperforms DFlash-SFT even
under the same verification width (Table~\ref{tab:unseen_schema}).
Fine-tuning DChord takes approximately 45 minutes on two GPUs.

\subsection{Ablations and Analysis}
\label{sec:ablations}

\paragraph{PairDraft.}
We examine the effects of task-specific fine-tuning, schema injection, compressed pair-level drafting, and verification width. 
Table~\ref{tab:pairdraft_ablation} reports mean acceptance length $\tau$ on Qwen3.5-4B under single-request greedy decoding. 
All methods use 15 prediction positions per round.

\textit{Effect of task-specific fine-tuning.}
To isolate the contribution of fine-tuning, we fine-tune the released DFlash checkpoint on the same training data as DChord with comparable training settings, yielding DFlash-SFT (16).
Fine-tuning increases mean acceptance length from 8.483 to 11.623.
However, 28.84\% of first rejections still occur at schema-key positions (Appendix~\ref{app:rejection_rate_schema_key}), leaving room for improvement through explicit use of known structure. 

\textit{Effect of schema injection.}
We introduce two schema-injection strategies for DFlash.
Pair-Schema-Aware DFlash injects the next schema-key at each field boundary and starts a new drafting round. 
Discarding proposals beyond the current value reduces mean acceptance length from 8.483 to 6.469.
Schema-Aware DFlash replaces predicted schema-keys with known ones at their original positions while retaining subsequent value proposals, increasing mean acceptance length to 10.734.
Applying the same strategy to DFlash-SFT further increases its acceptance length from 11.623 to 12.396 ($+6.7\%$), showing that schema injection remains beneficial after fine-tuning.

\textit{Effect of compressed pair-level drafting.}
PairDraft frees the positions that Schema-Aware DFlash spends on schema-keys to predict more schema-values and end markers per round.
To isolate the benefit of compressed drafting, we compare DChord (16) with Schema-Aware DFlash-SFT (16) under the same verification width. 
As shown in Table~\ref{tab:pairdraft_ablation}, DChord (16) outperforms Schema-Aware DFlash-SFT (16) on all four datasets, achieving an \textbf{11.8\%} higher mean acceptance length (13.856 $vs.$ 12.396). 
With a wider verification budget, DChord can verify more of the expanded draft, further increasing mean acceptance length to 21.533 without additional draft predictions.

\paragraph{PairCut.}
Figure~\ref{fig:paircut_sft_ablation} compares three verification strategies within DChord on CUB. 
No Pruning verifies the full expanded draft. 
Conf-based follows D-Cut~\citep{liu2026dcut}, using a shared confidence for injected positions estimated from held-out DFlash traces and drafter confidence for learned values. 
PairCut gives injected keys unit scores and extends verification across them when additional queries incur little latency.
At $C=32$, PairCut improves throughput over Conf-based by \textbf{9.82\%}.
The gain reaches \textbf{10.40\%} at $C=64$, even as absolute throughput levels off beyond $C=32$. 

\section{Related Work}
\label{sec:related-work}

\paragraph{Structured and constrained decoding.}
Grammar-constrained decoding restricts valid continuations to enforce structured outputs~\citep{geng2023grammar}. SGLang~\citep{zheng2024sglang} accelerates deterministic spans through finite-state-machine-based decoding and XGrammar reduces grammar-processing overhead ~\citep{dong2025xgrammar}. 
These methods accelerate constraint enforcement but do not themselves parallelize the generation of input-dependent field values. 
DChord uses speculative decoding to predict multiple schema-values in parallel, accelerating their generation.

\paragraph{Speculative decoding.}
Speculative decoding accelerates autoregressive generation through drafting and batched target verification~\citep{leviathan2023speculative,chen2023speculative,xia2024unlocking}.
Recent work improves efficiency through draft--target separation~\citep{liu2025pearl,kumar2026speculative}, loose verification~\citep{narasimhan2025faster}, partial verification~\citep{kumar2025hispec}, and stronger parallel drafting~\citep{li2025eagle3,chen2026dflash,cheng2026dspark}.
Other work exploits task-, query-, or language-specific distributions while retaining token-level drafting over the serialized output~\citep{zhou2024distillspec,pmlr-v235-liu24y,yi2024towards}.
However, these methods may underexploit stable regularities in practical domains. DChord exploits schema structure by drafting only schema-values and their boundaries and inserting schema-keys directly.

\paragraph{Adaptive drafting and verification.}
Adaptive methods trade candidate coverage against drafting and verification cost~\citep{zhen2025taming}.
AdaEAGLE adapts draft length at each decoding step~\citep{zhang2024adaeagle}. 
D-Cut~\citep{liu2026dcut} and ECHO~\citep{hu2026echo} use token confidence to control target verification, while DSpark~\citep{cheng2026dspark} uses a pretrained confidence head for its verification decisions.
These methods make verification decisions at token granularity without distinguishing schema-determined keys from predicted values in their confidence estimates. 
PairCut assigns unit confidence to injected keys and uses the resulting prefix scores to prioritize verification toward subsequent values.

\section{Conclusion}
\label{sec:conclusion}

We introduce DChord, a schema-aware speculative decoding framework for structured generation. 
It consists of two components: PairDraft and PairCut. 
PairDraft uses a diffusion-based drafter conditioned on the encoded decoding state to jointly predict schema-values and their end markers. 
The PSM tracks the decoding state and injects schema-keys to reconstruct complete drafts, while the DSE encodes the current state to condition the drafter. 
PairCut further addresses the increased target verification cost caused by expanding drafts under high concurrency.
It exploits the difference between deterministic schema-keys and uncertain schema-values to increase acceptance length with negligible additional target latency. 
We evaluate DChord on three target models and four schema-determined tasks under two sampling regimes, comparing it against AR and four recent speculative decoding methods.
At concurrency 16, DChord achieves up to $3.63\times$ throughput speedup over AR and up to $1.63\times$ the throughput of the strongest competing speculative method.

\clearpage
\subsection*{AI use statement}
Generative AI tools were used to assist with manuscript polish, and feedback on experimental design and presentation. All technical decisions, experiments, results, and claims were reviewed and verified by the authors, who take full responsibility for the content of this work.

\subsection*{Reproducibility statement}
The main text describes the design of DChord, including draft construction, target verification, and verification width selection. 
Appendix~\ref{app:training} details the training data and configurations, and Appendix~\ref{app:checkpoints} identifies the publicly available target models and baseline drafter checkpoints used in our experiments. 
The additional evaluation settings and results are provided in Appendix~\ref{app:experimental_details}.
These details are intended to support independent reimplementation and evaluation of DChord.

\bibliography{iclr2027_conference}

@InProceedings{leviathan2023speculative,
  title = 	 {Fast Inference from Transformers via Speculative Decoding},
  author =       {Leviathan, Yaniv and Kalman, Matan and Matias, Yossi},
  booktitle = 	 {Proceedings of the 40th International Conference on Machine Learning},
  pages = 	 {19274--19286},
  year = 	 {2023},
  editor = 	 {Krause, Andreas and Brunskill, Emma and Cho, Kyunghyun and Engelhardt, Barbara and Sabato, Sivan and Scarlett, Jonathan},
  volume = 	 {202},
  series = 	 {Proceedings of Machine Learning Research},
  month = 	 {23--29 Jul},
  publisher =    {PMLR},
  url = 	 {https://proceedings.mlr.press/v202/leviathan23a.html}
}

@misc{liu2026dcut,
      title={D-cut: Adaptive Verification Depth Pruning for Batched Speculative Decoding}, 
      author={Tianyu Liu and Yuhao Shen and Rui Cen and Junhan Shi and Jiebin Zhang and Guangshuo Qin and Hong Liu and Song Liu and Guanghua Yu and Jianchen Zhu},
      year={2026},
      eprint={2607.14647},
      archivePrefix={arXiv},
      primaryClass={cs.CL},
      url={https://arxiv.org/abs/2607.14647}, 
}

@misc{chen2023speculative,
      title={Accelerating Large Language Model Decoding with Speculative Sampling}, 
      author={Charlie Chen and Sebastian Borgeaud and Geoffrey Irving and Jean-Baptiste Lespiau and Laurent Sifre and John Jumper},
      year={2023},
      eprint={2302.01318},
      archivePrefix={arXiv},
      primaryClass={cs.CL},
      url={https://arxiv.org/abs/2302.01318}, 
}

@inproceedings{zheng2024sglang,
 author = {Zheng, Lianmin and Yin, Liangsheng and Xie, Zhiqiang and Sun, Chuyue and Huang, Jeff and Yu, Cody Hao and Cao, Shiyi and Kozyrakis, Christos and Stoica, Ion and Gonzalez, Joseph E. and Barrett, Clark and Sheng, Ying},
 booktitle = {Advances in Neural Information Processing Systems},
 doi = {10.52202/079017-2000},
 editor = {A. Globerson and L. Mackey and D. Belgrave and A. Fan and U. Paquet and J. Tomczak and C. Zhang},
 pages = {62557--62583},
 publisher = {Curran Associates, Inc.},
 title = {SGLang: Efficient Execution of Structured Language Model Programs},
 url = {https://proceedings.neurips.cc/paper_files/paper/2024/file/724be4472168f31ba1c9ac630f15dec8-Paper-Conference.pdf},
 volume = {37},
 year = {2024}
}

@inproceedings{geng2023grammar,
    title = "Grammar-Constrained Decoding for Structured {NLP} Tasks without Finetuning",
    author = "Geng, Saibo  and
      Josifoski, Martin  and
      Peyrard, Maxime  and
      West, Robert",
    editor = "Bouamor, Houda  and
      Pino, Juan  and
      Bali, Kalika",
    booktitle = "Proceedings of the 2023 Conference on Empirical Methods in Natural Language Processing",
    month = dec,
    year = "2023",
    address = "Singapore",
    publisher = "Association for Computational Linguistics",
    url = "https://aclanthology.org/2023.emnlp-main.674/",
    doi = "10.18653/v1/2023.emnlp-main.674",
    pages = "10932--10952"
}

@misc{qwen2026qwen35,
    title = {Qwen3.5: Towards Native Multimodal Agents},
    url = {https://qwen.ai/blog?id=qwen3.5},
    author = {Qwen Team},
    month = {February},
    year = {2026}
}

@InProceedings{liu2015celeba,
author = {Liu, Ziwei and Luo, Ping and Wang, Xiaogang and Tang, Xiaoou},
title = {Deep Learning Face Attributes in the Wild},
booktitle = {Proceedings of the IEEE International Conference on Computer Vision (ICCV)},
month = {December},
year = {2015}
}

@software{marqo2024kagl,
author = {Jung, Myong Chol and Clark, Jesse},
month = aug,
title = {{Marqo-FashionCLIP and Marqo-FashionSigLIP}},
url = {https://github.com/marqo-ai/marqo-FashionCLIP},
version = {1.0.0},
year = {2024}
}

@techreport{wah2011cub,
    Title = {The Caltech-UCSD Birds-200-2011 Dataset},
    Author = {Wah, C. and Branson, S. and Welinder, P. and Perona, P. and Belongie, S.},
    Year = {2011},
    Institution = {California Institute of Technology},
    Number = {CNS-TR-2011-001}
}

@inproceedings{bu2021asap,
    title = "{ASAP}: A {C}hinese Review Dataset Towards Aspect Category Sentiment Analysis and Rating Prediction",
    author = "Bu, Jiahao  and
      Ren, Lei  and
      Zheng, Shuang  and
      Yang, Yang  and
      Wang, Jingang  and
      Zhang, Fuzheng  and
      Wu, Wei",
    booktitle = "Proceedings of the 2021 Conference of the North American Chapter of the Association for Computational Linguistics: Human Language Technologies",
    month = jun,
    year = "2021",
    address = "Online",
    publisher = "Association for Computational Linguistics",
    url = "https://www.aclweb.org/anthology/2021.naacl-main.167",
    pages = "2069--2079"
}

@inproceedings{chen2026dflash,
  title     = {{DFlash: Block Diffusion for Flash Speculative Decoding}},
  author    = {Chen, Jian and Liang, Yesheng and Liu, Zhijian},
  booktitle = {Proceedings of the International Conference on Machine Learning (ICML)},
  year      = {2026}
}

@inproceedings{li2025eagle3,
 author = {Li, Yuhui and Wei, Fangyun and Zhang, Chao and Zhang, Hongyang},
 booktitle = {Advances in Neural Information Processing Systems},
 doi = {10.52202/085713-4562},
 editor = {D. Belgrave and C. Zhang and H. Lin and R. Pascanu and P. Koniusz and M. Ghassemi and N. Chen},
 pages = {136737--136756},
 publisher = {Curran Associates, Inc.},
 title = {EAGLE-3: Scaling up Inference Acceleration of Large Language Models via Training-Time Test},
 url = {https://proceedings.neurips.cc/paper_files/paper/2025/file/c7b5a35ea98b62512a869c19ea7b03cb-Paper-Conference.pdf},
 volume = {38, Main Conference},
 year = {2025}
}

@misc{cheng2026dspark,
      title={DSpark: Confidence-Scheduled Speculative Decoding with Semi-Autoregressive Generation}, 
      author={Xin Cheng and Xingkai Yu and Chenze Shao and Jiashi Li and Yunfan Xiong and Yi Qian and Jiaqi Zhu and Shirong Ma and Xiaokang Zhang and Jiasheng Ye and Qinyu Chen and Chengqi Deng and Jiping Yu and Damai Dai and Zhengyan Zhang and Yixuan Wei and Yixuan Tan and Wenkai Yang and Runxin Xu and Yu Wu and Zhean Xu and Xuanyu Wang and Muyang Chen and Rui Tian and Xiao Bi and Zhewen Hao and Shaoyuan Chen and Huanqi Cao and Wentao Zhang and Anyi Xu and Huishuai Zhang and Dongyan Zhao and Wenfeng Liang},
      year={2026},
      eprint={2607.05147},
      archivePrefix={arXiv},
      primaryClass={cs.AI},
      url={https://arxiv.org/abs/2607.05147}, 
}

@misc{brown2024ddd,
      title={Dynamic Depth Decoding: Faster Speculative Decoding for LLMs}, 
      author={Oscar Brown and Zhengjie Wang and Andrea Do and Nikhil Mathew and Cheng Yu},
      year={2024},
      eprint={2409.00142},
      archivePrefix={arXiv},
      primaryClass={cs.CL},
      url={https://arxiv.org/abs/2409.00142}, 
}

@misc{zhang2024adaeagle,
      title={AdaEAGLE: Optimizing Speculative Decoding via Explicit Modeling of Adaptive Draft Structures}, 
      author={Situo Zhang and Hankun Wang and Da Ma and Zichen Zhu and Lu Chen and Kunyao Lan and Kai Yu},
      year={2024},
      eprint={2412.18910},
      archivePrefix={arXiv},
      primaryClass={cs.AI},
      url={https://arxiv.org/abs/2412.18910}, 
}

@misc{qwen2026qwen36,
    title = {{Qwen3.6-35B-A3B}: Agentic Coding Power, Now Open to All},
    url = {https://qwen.ai/blog?id=qwen3.6-35b-a3b},
    author = {{Qwen Team}},
    month = {April},
    year = {2026}
}

@misc{google2026gemma4,
      title={Gemma 4 Technical Report}, 
      author={Gemma Team},
      year={2026},
      eprint={2607.02770},
      archivePrefix={arXiv},
      primaryClass={cs.CL},
      url={https://arxiv.org/abs/2607.02770}, 
}

@article{wang2026function,
author = {Wang, Maolin and Zhang, Yingyi and Yu, Bowen and Hao, Bingguang and Peng, Cunyin and Chen, Yicheng and Zhou, Wei and Gu, Jinjie and Zhuang, Chenyi and Guo, Ruocheng and Wang, Wanyu and Zhao, Xiangyu},
title = {Function Calling in Large Language Models: Industrial Practices, Challenges, and Future Directions},
year = {2026},
issue_date = {July 2026},
publisher = {Association for Computing Machinery},
address = {New York, NY, USA},
volume = {58},
number = {9},
issn = {0360-0300},
url = {https://doi.org/10.1145/3788284},
doi = {10.1145/3788284},
journal = {ACM Comput. Surv.},
month = feb,
articleno = {238},
numpages = {37}
}

@inproceedings{liu2024we,
author = {Liu, Michael Xieyang and Liu, Frederick and Fiannaca, Alexander J. and Koo, Terry and Dixon, Lucas and Terry, Michael and Cai, Carrie J.},
title = {"We Need Structured Output": Towards User-centered Constraints on Large Language Model Output},
year = {2024},
isbn = {9798400703317},
publisher = {Association for Computing Machinery},
address = {New York, NY, USA},
url = {https://doi.org/10.1145/3613905.3650756},
doi = {10.1145/3613905.3650756},
booktitle = {Extended Abstracts of the CHI Conference on Human Factors in Computing Systems},
articleno = {10},
numpages = {9},
location = {Honolulu, HI, USA},
series = {CHI EA '24}
}

@inproceedings{dong2025xgrammar,
 author = {Dong, Yixin and Ruan, Charlie F. and Cai, Yaxing and Xu, Ziyi and Zhao, Yilong and Lai, Ruihang and Chen, Tianqi},
 booktitle = {Proceedings of Machine Learning and Systems},
 editor = {M. Zaharia and G. Joshi and Y. Lin},
 pages = {},
 publisher = {MLSys},
 title = {XGrammar: Flexible and Efficient Structured Generation Engine for Large Language Models},
 url = {https://proceedings.mlsys.org/paper_files/paper/2025/file/5c20ca4b0b20b0bd2f1d839dc605e70f-Paper-Conference.pdf},
 volume = {7},
 year = {2025}
}

@misc{geng2025jsonschemabench,
      title={JSONSchemaBench: A Rigorous Benchmark of Structured Outputs for Language Models}, 
      author={Saibo Geng and Hudson Cooper and Michał Moskal and Samuel Jenkins and Julian Berman and Nathan Ranchin and Robert West and Eric Horvitz and Harsha Nori},
      year={2025},
      eprint={2501.10868},
      archivePrefix={arXiv},
      primaryClass={cs.CL},
      url={https://arxiv.org/abs/2501.10868}, 
}

@misc{kumar2026speculative,
      title={Speculative Speculative Decoding}, 
      author={Tanishq Kumar and Tri Dao and Avner May},
      year={2026},
      eprint={2603.03251},
      archivePrefix={arXiv},
      primaryClass={cs.LG},
      url={https://arxiv.org/abs/2603.03251}, 
}

@inproceedings{narasimhan2025faster,
 author = {Narasimhan, Harikrishna and Jitkrittum, Wittawat and Rawat, Ankit Singh and Kim, Seungyeon and Gupta, Neha and Menon, Aditya Krishna and Kumar, Sanjiv},
 booktitle = {International Conference on Learning Representations},
 editor = {Y. Yue and A. Garg and N. Peng and F. Sha and R. Yu},
 pages = {44949--44987},
 title = {Faster Cascades via Speculative Decoding},
 url = {https://proceedings.iclr.cc/paper_files/paper/2025/file/6f43166f50f26e8d8f3edc5545b0749f-Paper-Conference.pdf},
 volume = {2025},
 year = {2025}
}

@misc{hu2026echo,
      title={ECHO: Elastic Speculative Decoding with Sparse Gating for High-Concurrency Scenarios}, 
      author={Xinyi Hu and Yuhao Shen and Baolin Zhang and Hengxin Zhang and Jun Dai and Shuang Ge and Lei Chen and Yue Li and Mingcheng Wan},
      year={2026},
      eprint={2604.09603},
      archivePrefix={arXiv},
      primaryClass={cs.DC},
      url={https://arxiv.org/abs/2604.09603}, 
}

@inproceedings{liu2025pearl,
 author = {Liu, Tianyu and Li, Yun and Lv, Qitan and Liu, Kai and Zhu, Jianchen and Hu, Winston and Sun, Xiao},
 booktitle = {International Conference on Learning Representations},
 editor = {Y. Yue and A. Garg and N. Peng and F. Sha and R. Yu},
 pages = {1085--1104},
 title = {PEARL: Parallel Speculative Decoding with Adaptive Draft Length},
 url = {https://proceedings.iclr.cc/paper_files/paper/2025/file/03b1043052700b1a471996b0baf309d4-Paper-Conference.pdf},
 volume = {2025},
 year = {2025}
}

@misc{kumar2025hispec,
      title={HiSpec: Hierarchical Speculative Decoding for LLMs}, 
      author={Avinash Kumar and Sujay Sanghavi and Poulami Das},
      year={2026},
      eprint={2510.01336},
      archivePrefix={arXiv},
      primaryClass={cs.CL},
      url={https://arxiv.org/abs/2510.01336}, 
}

@inproceedings{ding2026survey,
    title = "A Survey on {MLLM}-based Visually Rich Document Understanding: Methods, Challenges, and Emerging Trends",
    author = "Ding, Yihao  and
      Luo, Siwen  and
      Dai, Yue  and
      Jiang, Yanbei  and
      Li, Zechuan  and
      Sun, Qiang  and
      Martin, Geoffrey  and
      Liu, Wei  and
      Peng, Yifan",
    editor = "Liakata, Maria  and
      Moreira, Viviane P.  and
      Zhang, Jiajun  and
      Jurgens, David",
    booktitle = "Findings of the {A}ssociation for {C}omputational {L}inguistics: {ACL} 2026",
    month = jul,
    year = "2026",
    address = "San Diego, California, United States",
    publisher = "Association for Computational Linguistics",
    url = "https://aclanthology.org/2026.findings-acl.652/",
    doi = "10.18653/v1/2026.findings-acl.652",
    pages = "13319--13340",
    ISBN = "979-8-89176-395-1"
}

@article{rombach2025deep,
author = {Rombach, Alexander Michael and Fettke, Peter},
title = {Deep Learning Based Key Information Extraction from Business Documents: Systematic Literature Review},
year = {2025},
issue_date = {January 2026},
publisher = {Association for Computing Machinery},
address = {New York, NY, USA},
volume = {58},
number = {2},
issn = {0360-0300},
url = {https://doi.org/10.1145/3749369},
doi = {10.1145/3749369},
journal = {ACM Comput. Surv.},
month = sep,
articleno = {45},
numpages = {37}
}

@inproceedings{xia2024unlocking,
    title = "Unlocking Efficiency in Large Language Model Inference: A Comprehensive Survey of Speculative Decoding",
    author = "Xia, Heming  and
      Yang, Zhe  and
      Dong, Qingxiu  and
      Wang, Peiyi  and
      Li, Yongqi  and
      Ge, Tao  and
      Liu, Tianyu  and
      Li, Wenjie  and
      Sui, Zhifang",
    editor = "Ku, Lun-Wei  and
      Martins, Andre  and
      Srikumar, Vivek",
    booktitle = "Findings of the Association for Computational Linguistics: ACL 2024",
    month = aug,
    year = "2024",
    address = "Bangkok, Thailand",
    publisher = "Association for Computational Linguistics",
    url = "https://aclanthology.org/2024.findings-acl.456/",
    doi = "10.18653/v1/2024.findings-acl.456",
    pages = "7655--7671"
}

@inproceedings{zhen2025taming,
    title = "Taming the Titans: A Survey of Efficient {LLM} Inference Serving",
    author = "Zhen, Ranran  and
      Li, Juntao  and
      Ji, Yixin  and
      Yang, Zhenlin  and
      Liu, Tong  and
      Xia, Qingrong  and
      Duan, Xinyu  and
      Wang, Zhefeng  and
      Huai, Baoxing  and
      Zhang, Min",
    booktitle = "Proceedings of the 18th International Natural Language Generation Conference",
    month = oct,
    year = "2025",
    address = "Hanoi, Vietnam",
    publisher = "Association for Computational Linguistics",
    url = "https://aclanthology.org/2025.inlg-main.32/",
    pages = "522--541"
}

@inproceedings{zhou2024distillspec,
 author = {Zhou, Yongchao and Lyu, Kaifeng and Rawat, Ankit Singh and Menon, Aditya Krishna and Rostamizadeh, Afshin and Kumar, Sanjiv and Kagy, Jean-Fran\c{c}ois and Agarwal, Rishabh},
 booktitle = {International Conference on Learning Representations},
 editor = {B. Kim and Y. Yue and S. Chaudhuri and K. Fragkiadaki and M. Khan and Y. Sun},
 pages = {32011--32050},
 title = {DistillSpec: Improving Speculative Decoding via Knowledge Distillation},
 url = {https://proceedings.iclr.cc/paper_files/paper/2024/file/8766fbc68e1ed1cdef712ce273e0a363-Paper-Conference.pdf},
 volume = {2024},
 year = {2024}
}

@InProceedings{pmlr-v235-liu24y,
  title = 	 {Online Speculative Decoding},
  author =       {Liu, Xiaoxuan and Hu, Lanxiang and Bailis, Peter and Cheung, Alvin and Deng, Zhijie and Stoica, Ion and Zhang, Hao},
  booktitle = 	 {Proceedings of the 41st International Conference on Machine Learning},
  pages = 	 {31131--31146},
  year = 	 {2024},
  editor = 	 {Salakhutdinov, Ruslan and Kolter, Zico and Heller, Katherine and Weller, Adrian and Oliver, Nuria and Scarlett, Jonathan and Berkenkamp, Felix},
  volume = 	 {235},
  series = 	 {Proceedings of Machine Learning Research},
  month = 	 {21--27 Jul},
  publisher =    {PMLR},
  url = 	 {https://proceedings.mlr.press/v235/liu24y.html}
}

@inproceedings{yi2024towards,
    title = "Towards Fast Multilingual {LLM} Inference: Speculative Decoding and Specialized Drafters",
    author = "Yi, Euiin  and
      Kim, Taehyeon  and
      Jeung, Hongseok  and
      Chang, Du-Seong  and
      Yun, Se-Young",
    editor = "Al-Onaizan, Yaser  and
      Bansal, Mohit  and
      Chen, Yun-Nung",
    booktitle = "Proceedings of the 2024 Conference on Empirical Methods in Natural Language Processing",
    month = nov,
    year = "2024",
    address = "Miami, Florida, USA",
    publisher = "Association for Computational Linguistics",
    url = "https://aclanthology.org/2024.emnlp-main.602/",
    doi = "10.18653/v1/2024.emnlp-main.602",
    pages = "10789--10802"
}

@misc{dagdelen2024structured,
      title={Structured information extraction from complex scientific text with fine-tuned large language models}, 
      author={Alexander Dunn and John Dagdelen and Nicholas Walker and Sanghoon Lee and Andrew S. Rosen and Gerbrand Ceder and Kristin Persson and Anubhav Jain},
      year={2022},
      eprint={2212.05238},
      archivePrefix={arXiv},
      primaryClass={cs.CL},
      url={https://arxiv.org/abs/2212.05238}, 
}

@inproceedings{jin-etal-2024-mm,
    title = "{MM}-{SOC}: Benchmarking Multimodal Large Language Models in Social Media Platforms",
    author = "Jin, Yiqiao  and
      Choi, Minje  and
      Verma, Gaurav  and
      Wang, Jindong  and
      Kumar, Srijan",
    editor = "Ku, Lun-Wei  and
      Martins, Andre  and
      Srikumar, Vivek",
    booktitle = "Findings of the {A}ssociation for {C}omputational {L}inguistics: {ACL} 2024",
    month = aug,
    year = "2024",
    address = "Bangkok, Thailand",
    publisher = "Association for Computational Linguistics",
    url = "https://aclanthology.org/2024.findings-acl.370/",
    doi = "10.18653/v1/2024.findings-acl.370",
    pages = "6192--6210"
}

@inproceedings{yang-etal-2018-hotpotqa,
    title = "{H}otpot{QA}: A Dataset for Diverse, Explainable Multi-hop Question Answering",
    author = "Yang, Zhilin  and
      Qi, Peng  and
      Zhang, Saizheng  and
      Bengio, Yoshua  and
      Cohen, William  and
      Salakhutdinov, Ruslan  and
      Manning, Christopher D.",
    editor = "Riloff, Ellen  and
      Chiang, David  and
      Hockenmaier, Julia  and
      Tsujii, Jun{'}ichi",
    booktitle = "Proceedings of the 2018 Conference on Empirical Methods in Natural Language Processing",
    month = oct # "-" # nov,
    year = "2018",
    address = "Brussels, Belgium",
    publisher = "Association for Computational Linguistics",
    url = "https://aclanthology.org/D18-1259/",
    doi = "10.18653/v1/D18-1259",
    pages = "2369--2380"
}

@article{li2023sparse,
  title={E-sparse: Boosting the large language model inference through entropy-based n: M sparsity},
  author={Li, Yun and Niu, Lin and Zhang, Xipeng and Liu, Kai and Zhu, Jianchen and Kang, Zhanhui},
  journal={arXiv preprint arXiv:2310.15929},
  year={2023}
}

@inproceedings{li2021boosting,
  title={Boosting mobile CNN inference through semantic memory},
  author={Li, Yun and Zhang, Chen and Han, Shihao and Zhang, Li Lyna and Yin, Baoqun and Liu, Yunxin and Xu, Mengwei},
  booktitle={Proceedings of the 29th ACM International Conference on Multimedia},
  pages={2362--2371},
  year={2021}
}
\bibliographystyle{iclr2027_conference}

% Uncomment when appendix material is added.
\clearpage
\appendix
\section{Appendix}
\label{app:experimental_details}

\subsection{Training Data and Configurations}
\label{app:training}
Each dataset uses a frozen prompt, field order, and serialization format. The visual tasks receive an image and a textual instruction with one format example. ASAP is a text-only task, receiving a restaurant review and a textual demonstration.

Among the four datasets, the smallest training set contains approximately 5,900 samples. To ensure a balanced training corpus, we sample 5,900 training samples from each dataset, yielding 23,600 samples in total.
Training supervision is constructed by extracting schema-values and appending \texttt{<END\_VALUE>} to each value. The end marker is used only by the drafter and is excluded in the target verification. Single-request evaluation uses 128 held-out examples per dataset, concurrent evaluation uses 512 held-out examples per dataset.

Table~\ref{tab:training} reports the Qwen3.5-4B training configuration. Target features are extracted online on one GPU and consumed by drafter training on the other GPU. Target feature-layer indices follow the target-specific draft configuration. 

\begin{table}[ht]
\centering\small
\caption{Qwen3.5-4B training configuration.}
\label{tab:training}
\begin{tabular}{ll}
\toprule
Setting & Value\\
\midrule
Initialization & Corresponding open-source DFlash checkpoint\\
Training / validation examples per dataset & 5,900 / 512\\
Epochs / random seed & 3 / 20260907\\
Anchors per sample / windows per chunk & 16 / 4\\
Draft prediction positions & 15\\
Learning rate & $10^{-5}$ \\
Optimizer & AdamW, $\beta=(0.9,0.95)$\\
Weight decay / gradient clipping & 0.01 / 1.0\\
Compute / trainable parameters and gradients & BF16 / FP32\\
Frozen parameters & Target and token embeddings\\
Training target backend & Hugging Face SDPA\\
\bottomrule
\end{tabular}
\end{table}

\subsection{Open-source Checkpoints in Experiments}
\label{app:checkpoints}

Table~\ref{tab:checkpoints} lists the open-source checkpoints used in our experiments. 
For the two Qwen models, MTP uses the prediction head included in the target checkpoint and requires no separate drafter checkpoint. 

\begin{table}[ht]
\centering
\caption{Sources of the open-source speculative decoding checkpoints.}
\label{tab:checkpoints}
\small
\setlength{\tabcolsep}{5pt}
\begin{tabular}{@{}lll@{}}
\toprule
Target model & Method & Checkpoint source \\
\midrule
Qwen3.5-4B
& DFlash
& \href{https://huggingface.co/z-lab/Qwen3.5-4B-DFlash}
       {\texttt{z-lab/Qwen3.5-4B-DFlash}} \\
& MTP & Included in the target checkpoint \\
\midrule
Qwen3.6-35B-A3B
& DFlash
& \href{https://huggingface.co/z-lab/Qwen3.6-35B-A3B-DFlash}
       {\texttt{z-lab/Qwen3.6-35B-A3B-DFlash}} \\
& MTP & Included in the target checkpoint \\
\midrule
Gemma4-12B
& DFlash
& \href{https://huggingface.co/z-lab/gemma4-12B-it-DFlash}
       {\texttt{z-lab/gemma4-12B-it-DFlash}} \\
& DSpark
& \href{https://huggingface.co/deepseek-ai/dspark_gemma4_12b_block7}
       {\texttt{deepseek-ai/dspark\_gemma4\_12b\_block7}} \\
& EAGLE3
& \href{https://huggingface.co/deepseek-ai/eagle3_gemma4_12b_ttt7}
       {\texttt{deepseek-ai/eagle3\_gemma4\_12b\_ttt7}} \\
\bottomrule
\end{tabular}
\end{table}

\subsection{End-boundary prediction.}
We compare DChord with two alternative strategies for determining schema-value boundaries.
The \emph{Static-length} baseline, inspired by DDD~\citep{brown2024ddd}, assigns each pair a fixed length estimated from the training-set length distribution and does not adapt to the input at inference time.
The \emph{MLP-length} baseline, inspired by AdaEAGLE~\citep{zhang2024adaeagle}, uses an additional single-layer MLP to predict the value length from the current input.
We report end-position accuracy as well as Acc@2 and Acc@4, the fractions of cases in which the boundaries of two or four consecutive schema-values are all predicted correctly. 
Our boundary evaluation covers KAGL, CUB, and ASAP; CelebA is excluded because its schema-values are single-token Boolean values with no boundary-length variation. 

\begin{figure*}[ht]
\centering
\includegraphics[width=0.95\textwidth]{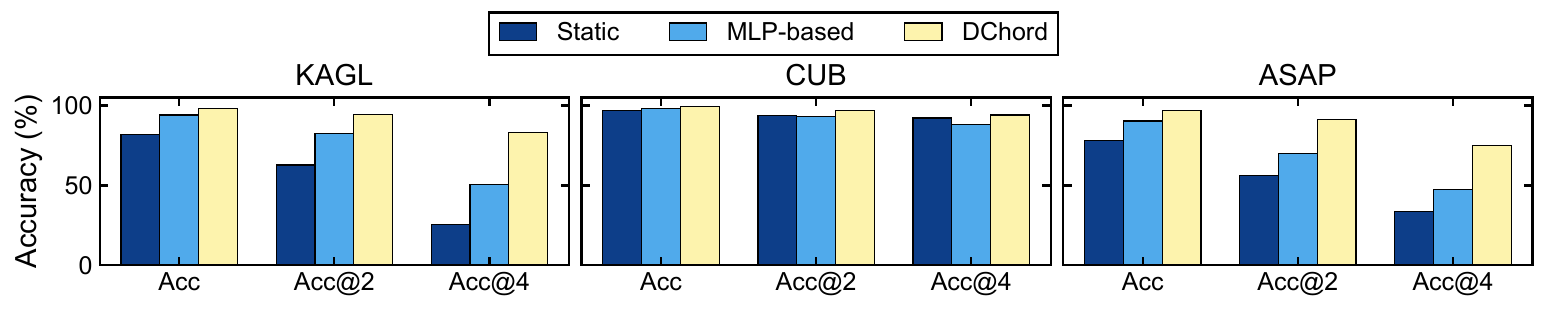}
\caption{Dynamic value-length prediction accuracy on KAGL, CUB, and ASAP. Each sample contributes 16 randomly selected legal anchors.}
\label{fig:length_ablation}
\end{figure*}

As shown in Figure~\ref{fig:length_ablation}, DChord achieves average Acc, Acc@2, and Acc@4 of \textbf{98.05\%}, \textbf{94.15\%}, and \textbf{84.16\%}, respectively, outperforming both alternatives.
These results show that jointly predicting value content and end markers yields more accurate boundaries, particularly across consecutive schema-values, than either fixed lengths or a separate length-prediction head.

\subsection{Rejections on schema-determined structure}
\label{app:rejection_rate_schema_key}
We compare first rejections at schema-key positions for DFlash,
DFlash-SFT, and DChord. Among decoding rounds containing a rejection, we measure the fraction whose first rejection occurs at a schema-key position. 
As shown in Table~\ref{tab:structure_rejections}, this fraction decreases from \textbf{51.75\%} for DFlash to \textbf{28.84\%} for DFlash-SFT, averaged equally across the four datasets. Fine-tuning therefore reduces, but does not eliminate, rejections at schema-key positions. 
DChord records no first rejections at schema-key positions across the four evaluated datasets.

\begin{table}[ht]
\centering
\caption{First-rejection rate at non-value positions on Qwen3.5-4B with format constraints (\%; lower is better).
Among decoding rounds containing a rejection, we report the fraction whose first rejection occurs at a non-value position.
AVG is the unweighted mean across the four datasets.}
\label{tab:structure_rejections}
\small
\setlength{\tabcolsep}{6pt}
\renewcommand{\arraystretch}{0.85}
\begin{tabular}{@{}lrrrrr@{}}
\toprule
Method & CelebA & KAGL & CUB & ASAP & AVG \\
\midrule
DFlash & 82.04 & 33.03 & 68.62 & 23.31 & 51.75 \\
DFlash-SFT & 45.32 & 24.41 & 22.73 & 22.90 & 28.84 \\
\textbf{DChord} & \textbf{0.00} & \textbf{0.00} & \textbf{0.00} & \textbf{0.00} & \textbf{0.00} \\
\bottomrule
\end{tabular}
\end{table}

\subsection{Additional Information for Datasets in Generalization Experiments}
\label{app:generalization_datasets}

\paragraph{HotpotQA.}
HotpotQA~\citep{yang-etal-2018-hotpotqa} is a multi-hop question answering dataset.
Under the distractor setting, each input contains a question and ten
Wikipedia passages. We organize the output into five fields comprising
an answer, two source titles, and two evidence spans extracted from
the corresponding passages. Across 128 evaluation examples, answers
and source titles range from 1 to 12 tokens (mean 4.13), while evidence
spans range from 2 to 25 tokens (mean 8.98). Of the 256 evidence spans,
19 exceed the 15-token draft budget, averaging 19 tokens. The 15 examples
containing these spans form our long-value subset.

\paragraph{Memotion.}
Memotion~\citep{jin-etal-2024-mm} is a multimodal sentiment analysis dataset.
Each input consists of a meme image and its OCR text. The output contains
five fields covering sentiment, humor, sarcasm, offensiveness, and
motivation. Schema-values in the teacher-generated outputs range from
1 to 5 tokens, averaging 2.76 tokens.

\paragraph{Task adaptation.}
For each task, we register the corresponding schema in the PSM and
fine-tune both drafters on the same 4,000 training inputs while keeping
the target model frozen. All token lengths are measured using the
Qwen3.5-4B tokenizer.

\subsection{Schema-value lengths.}

We measure schema-value lengths using the Qwen3.5-4B tokenizer on 128 samples per dataset. Table~\ref{tab:value_length} shows that schema-value lengths vary across inputs in KAGL, CUB, and ASAP. All schema values in CelebA are single-token Booleans. DChord handles variable-length values by predicting where each value ends. The DSE provides the current decoding position, the drafter jointly predicts value tokens and end-of-value markers, and the PSM uses these markers to insert the corresponding schema keys when assembling the draft.

\begin{table}[ht]
    \centering
    \caption{Schema-value length statistics in tokens for 128 samples per dataset.}
    \label{tab:value_length}
    \small
    \begin{tabular}{@{}lrrrr@{}}
        \toprule
        Dataset & Mean & P25 & P75 & Range \\
        \midrule
        CelebA  & 1.00 & 1   & 1   & 1--1  \\
        KAGL    & 2.15 & 1   & 3   & 1--4  \\
        CUB     & 2.01 & 1   & 3   & 1--9  \\
        ASAP    & 2.00 & 1   & 3   & 1--3  \\
        \bottomrule
    \end{tabular}
\end{table}

\subsection{Single-request performance.}
Table~\ref{tab:single} reports TPOT speedup over AR and average acceptance length $\tau$ across three target models, four datasets, and both greedy ($T=0$) and stochastic ($T=1$) decoding.
DChord achieves the lowest TPOT and longest average acceptance length in all 24 model--dataset--temperature combinations.
At $T=0$, DChord's average TPOT speedups over AR are \textbf{6.31$\times$}, \textbf{7.47$\times$}, and \textbf{6.18$\times$} on Qwen3.5-4B, Qwen3.6-35B-A3B, and Gemma4-12B, respectively. 
At $T=1$, its average TPOT speedup over AR across the three models and four datasets is \textbf{5.86$\times$}.

\begin{table*}[ht]
\centering
\caption{TPOT speedup over AR and average acceptance length ($\tau$) at temperatures $T=0$ and $T=1$. Speedup is the AR TPOT divided by the method's TPOT on the same model and dataset. Parenthesized values in method names indicate the verification width. AVG is the unweighted arithmetic mean across the four datasets for each metric.}
\label{tab:single}
\scriptsize
\setlength{\tabcolsep}{2pt}
\resizebox{\textwidth}{!}{%
\begin{tabular}{cllrrrrrrrrrr}
\toprule
 & Model & Method & \multicolumn{2}{c}{CelebA} & \multicolumn{2}{c}{KAGL} & \multicolumn{2}{c}{CUB} & \multicolumn{2}{c}{ASAP} & \multicolumn{2}{c}{AVG} \\
\cmidrule(lr){4-5}\cmidrule(lr){6-7}\cmidrule(lr){8-9}\cmidrule(lr){10-11}\cmidrule(lr){12-13}
& & & Speedup & $\tau$ & Speedup & $\tau$ & Speedup & $\tau$ & Speedup & $\tau$ & Speedup & $\tau$ \\
\midrule
\multirow{17}{*}{$T=0$} & Qwen3.5-4B & AR & 1.00$\times$ & -- & 1.00$\times$ & -- & 1.00$\times$ & -- & 1.00$\times$ & -- & 1.00$\times$ & -- \\
& & MTP (8) & 2.70$\times$ & 6.299 & 1.96$\times$ & 5.039 & 2.29$\times$ & 5.301 & 2.68$\times$ & 6.139 & 2.41$\times$ & 5.695 \\
& & DFlash (16) & 3.32$\times$ & 8.442 & 2.25$\times$ & 6.101 & 3.22$\times$ & 8.056 & 4.38$\times$ & 11.334 & 3.29$\times$ & 8.483 \\
& & \textbf{DChord} & \textbf{7.33$\times$} & \textbf{24.999} & \textbf{4.76$\times$} & \textbf{15.613} & \textbf{6.60$\times$} & \textbf{23.141} & \textbf{6.54$\times$} & \textbf{22.378} & \textbf{6.31$\times$} & \textbf{21.533} \\
\cmidrule(lr){2-13}
& Qwen3.6-35B-A3B & AR & 1.00$\times$ & -- & 1.00$\times$ & -- & 1.00$\times$ & -- & 1.00$\times$ & -- & 1.00$\times$ & -- \\
& & MTP (8) & 2.66$\times$ & 7.045 & 1.53$\times$ & 4.905 & 2.09$\times$ & 5.610 & 2.68$\times$ & 6.947 & 2.24$\times$ & 6.127 \\
& & DFlash (16) & 4.36$\times$ & 10.330 & 2.05$\times$ & 5.218 & 3.70$\times$ & 8.617 & 5.27$\times$ & 12.312 & 3.84$\times$ & 9.119 \\
& & \textbf{DChord} & \textbf{9.47$\times$} & \textbf{24.151} & \textbf{5.76$\times$} & \textbf{14.614} & \textbf{6.80$\times$} & \textbf{17.628} & \textbf{7.84$\times$} & \textbf{20.205} & \textbf{7.47$\times$} & \textbf{19.149} \\
\cmidrule(lr){2-13}
& Gemma4-12B & AR & 1.00$\times$ & -- & 1.00$\times$ & -- & 1.00$\times$ & -- & 1.00$\times$ & -- & 1.00$\times$ & -- \\
& & EAGLE3 (8) & 3.38$\times$ & 6.470 & 2.20$\times$ & 4.233 & 2.62$\times$ & 4.863 & 3.28$\times$ & 6.582 & 2.87$\times$ & 5.537 \\
& & DFlash (8) & 3.98$\times$ & 6.363 & 2.74$\times$ & 3.975 & 2.76$\times$ & 4.237 & 4.25$\times$ & 6.677 & 3.43$\times$ & 5.313 \\
& & DSpark (8) & 4.19$\times$ & 6.945 & 3.48$\times$ & 5.351 & 3.30$\times$ & 5.180 & 4.11$\times$ & 6.953 & 3.77$\times$ & 6.107 \\
& & DFlash (16) & 4.50$\times$ & 7.265 & 2.65$\times$ & 4.032 & 2.79$\times$ & 4.336 & 5.03$\times$ & 8.038 & 3.74$\times$ & 5.918 \\
& & \textbf{DChord} & \textbf{8.52$\times$} & \textbf{23.900} & \textbf{5.10$\times$} & \textbf{13.158} & \textbf{4.13$\times$} & \textbf{9.571} & \textbf{6.97$\times$} & \textbf{17.768} & \textbf{6.18$\times$} & \textbf{16.099} \\
\midrule
\multirow{17}{*}{$T=1$} & Qwen3.5-4B & AR & 1.00$\times$ & -- & 1.00$\times$ & -- & 1.00$\times$ & -- & 1.00$\times$ & -- & 1.00$\times$ & -- \\
& & MTP (8) & 2.62$\times$ & 6.248 & 1.73$\times$ & 4.648 & 2.00$\times$ & 4.620 & 2.52$\times$ & 6.014 & 2.22$\times$ & 5.383 \\
& & DFlash (16) & 3.30$\times$ & 8.348 & 2.04$\times$ & 5.834 & 2.38$\times$ & 5.966 & 4.09$\times$ & 10.864 & 2.95$\times$ & 7.753 \\
& & \textbf{DChord} & \textbf{6.99$\times$} & \textbf{22.155} & \textbf{3.85$\times$} & \textbf{10.624} & \textbf{4.44$\times$} & \textbf{14.588} & \textbf{5.70$\times$} & \textbf{19.183} & \textbf{5.25$\times$} & \textbf{16.638} \\
\cmidrule(lr){2-13}
& Qwen3.6-35B-A3B & AR & 1.00$\times$ & -- & 1.00$\times$ & -- & 1.00$\times$ & -- & 1.00$\times$ & -- & 1.00$\times$ & -- \\
& & MTP (8) & 2.67$\times$ & 6.913 & 1.19$\times$ & 3.769 & 2.05$\times$ & 5.443 & 2.53$\times$ & 6.830 & 2.11$\times$ & 5.739 \\
& & DFlash (16) & 4.37$\times$ & 10.215 & 1.47$\times$ & 3.770 & 3.34$\times$ & 7.644 & 4.93$\times$ & 12.023 & 3.53$\times$ & 8.413 \\
& & \textbf{DChord} & \textbf{8.45$\times$} & \textbf{21.615} & \textbf{4.09$\times$} & \textbf{10.159} & \textbf{5.75$\times$} & \textbf{14.461} & \textbf{7.07$\times$} & \textbf{18.845} & \textbf{6.34$\times$} & \textbf{16.270} \\
\cmidrule(lr){2-13}
& Gemma4-12B & AR & 1.00$\times$ & -- & 1.00$\times$ & -- & 1.00$\times$ & -- & 1.00$\times$ & -- & 1.00$\times$ & -- \\
& & EAGLE3 (8) & 3.30$\times$ & 6.473 & 2.19$\times$ & 4.328 & 2.52$\times$ & 4.712 & 3.30$\times$ & 6.577 & 2.83$\times$ & 5.522 \\
& & DFlash (8) & 3.92$\times$ & 6.382 & 2.71$\times$ & 3.974 & 2.63$\times$ & 4.074 & 4.29$\times$ & 6.656 & 3.39$\times$ & 5.271 \\
& & DSpark (8) & 4.15$\times$ & 6.959 & 3.60$\times$ & 5.493 & 3.15$\times$ & 5.031 & 4.10$\times$ & 6.936 & 3.75$\times$ & 6.105 \\
& & DFlash (16) & 4.38$\times$ & 7.275 & 2.66$\times$ & 4.060 & 2.64$\times$ & 4.180 & 5.01$\times$ & 7.976 & 3.67$\times$ & 5.873 \\
& & \textbf{DChord} & \textbf{7.95$\times$} & \textbf{23.488} & \textbf{5.22$\times$} & \textbf{13.192} & \textbf{3.63$\times$} & \textbf{8.411} & \textbf{7.12$\times$} & \textbf{17.522} & \textbf{5.98$\times$} & \textbf{15.653} \\
\bottomrule
\end{tabular}
}
\end{table*}

\subsection{Distribution Preservation}
\label{app:verification_correctness}
Compare DChord with autoregressive decoding using the same target model, schema constraints, deterministic key emission rules, and sampling settings. 
At a schema position with a prescribed token, both decoders emit that token. 
A predicted end marker only proposes a boundary. 
The token that closes the value is checked by the target, and rejection discards all later proposals. 
Both decoders therefore advance their schema state using committed tokens only.

At each checked position, let $p$ be the constrained target distribution conditioned on the committed prefix and $q$ the proposal distribution. 
Greedy verification commits the target argmax, accepting the draft token if it matches. 
Stochastic verification accepts a proposal $x$ with probability $\min\{1,p(x)/q(x)\}$ and, on rejection, samples a correction from the normalized residual $[p-q]_+$. 
In our implementation, $q$ is a point mass at $x$. 
Thus $x$ is emitted with probability $p(x)$, and, if rejection is possible, any $y\ne x$ is emitted with probability $(1-p(x))p(y)/(1-p(x))=p(y)$. 
Full acceptance yields a bonus from the target distribution at the next position. 
Since these rules agree with the reference decoder at each committed prefix, they preserve its output distribution.

\subsection{PairCut Scoring Rationale}
\label{app:paircut_rationale}
Let $A_i(w)$ be the number of draft tokens accepted from a submitted prefix of width $w$. Since acceptance is contiguous,
\vspace{-2em}
\begin{equation}
\mathbb{E}[A_i(w)] = \sum_{j=1}^{w}\Pr(A_i(w)\ge j).
\vspace{-1em}
\end{equation}
Each term is the product of the conditional acceptance probabilities through position $j$ by the chain rule. 
PairCut uses draft confidence as a proxy for these probabilities. 
Injected structure receives unit scores for selection, which do not override target checks at uncertain boundaries.

For example, consider a baseline cut just before two injected key tokens. 
A fixed bridge can retain both tokens if the budget permits. 
If both prefixes are fully accepted, the baseline bonus falls at the first key position, while the extended prefix commits both keys and places the bonus at the first value position. 
A value-tail extension additionally retains predicted value tokens, so Eq.~\ref{eq:paircut_candidate_score} scores their confidence-weighted gain per extra query and adjusts it by endpoint reach. 
A fixed bridge adds no learned prediction and is scored by conditional reach alone. 
The greedy ranking preserves every baseline width and stays within the extra query budget. 
The expectation identity motivates the scoring signal, while the effect of the allocation on throughput is evaluated empirically.

\subsection{Dataset Prompts}
\label{app:prompts}

\paragraph{CelebA.}
\begin{Verbatim}[fontsize=\footnotesize,breaklines=true,breakanywhere=true]
Inspect the current face image and classify all 40 CelebA attributes.
Return exactly one JSON object whose fields are the following boolean attributes in the listed order:
5_o_Clock_Shadow, Arched_Eyebrows, Attractive, Bags_Under_Eyes, Bald, Bangs, Big_Lips, Big_Nose, Black_Hair, Blond_Hair, Blurry, Brown_Hair, Bushy_Eyebrows, Chubby, Double_Chin, Eyeglasses, Goatee, Gray_Hair, Heavy_Makeup, High_Cheekbones, Male, Mouth_Slightly_Open, Mustache, Narrow_Eyes, No_Beard, Oval_Face, Pale_Skin, Pointy_Nose, Receding_Hairline, Rosy_Cheeks, Sideburns, Smiling, Straight_Hair, Wavy_Hair, Wearing_Earrings, Wearing_Hat, Wearing_Lipstick, Wearing_Necklace, Wearing_Necktie, Young.
The following synthetic object is a format-only one-shot example; its values are unrelated to the current image:
{"5_o_Clock_Shadow":true,"Arched_Eyebrows":false,"Attractive":true,"Bags_Under_Eyes":false,"Bald":true,"Bangs":false,"Big_Lips":true,"Big_Nose":false,"Black_Hair":true,"Blond_Hair":false,"Blurry":true,"Brown_Hair":false,"Bushy_Eyebrows":true,"Chubby":false,"Double_Chin":true,"Eyeglasses":false,"Goatee":true,"Gray_Hair":false,"Heavy_Makeup":true,"High_Cheekbones":false,"Male":true,"Mouth_Slightly_Open":false,"Mustache":true,"Narrow_Eyes":false,"No_Beard":true,"Oval_Face":false,"Pale_Skin":true,"Pointy_Nose":false,"Receding_Hairline":true,"Rosy_Cheeks":false,"Sideburns":true,"Smiling":false,"Straight_Hair":true,"Wavy_Hair":false,"Wearing_Earrings":true,"Wearing_Hat":false,"Wearing_Lipstick":true,"Wearing_Necklace":false,"Wearing_Necktie":true,"Young":false}
\end{Verbatim}

\paragraph{KAGL.}
\begin{Verbatim}[fontsize=\footnotesize,breaklines=true,breakanywhere=true]
Inspect the current fashion-product image and classify all seven product attributes.
Return exactly one JSON object whose string-valued fields appear in this order: gender, category1, category2, category3, baseColour, season, usage.

Use category1 for the broad product family, category2 for its intermediate family, and category3 for the most specific visible product type. Follow this hierarchy: clothing is normally Apparel -> Topwear/Bottomwear/etc. -> a specific garment; shoes are normally Footwear -> Shoes/Sandal/Flip Flops -> a specific shoe type; accessories are normally Accessories -> Bags/Watches/Eyewear/etc. -> a specific accessory. Infer baseColour as the dominant product colour. Infer season as the retail season best supported by visible style, thickness, coverage, and material. Infer usage as the most likely intended use, such as Casual, Sports, Formal, or Ethnic.

The following synthetic object is a format-only one-shot example; its values are unrelated to the current image:
{"gender":"Women","category1":"Apparel","category2":"Topwear","category3":"Tshirts","baseColour":"Navy Blue","season":"Fall","usage":"Casual"}
\end{Verbatim}

\paragraph{CUB.}
\begin{Verbatim}[fontsize=\footnotesize,breaklines=true,breakanywhere=true]
Analyze the bird in the image and describe its visible attributes. Return exactly one JSON object with all 28 keys in exactly the same order as the example. Every value must be a short lowercase English categorical label; use underscores or hyphens for multi-word values. Do not omit any key, do not use null, and do not add explanation.
Example output:
{"bill_shape":"all-purpose","wing_color":"brown","upperparts_color":"brown","underparts_color":"white","breast_pattern":"solid","back_color":"brown","tail_shape":"rounded_tail","upper_tail_color":"brown","head_pattern":"plain","breast_color":"white","throat_color":"white","eye_color":"black","bill_length":"shorter_than_head","forehead_color":"brown","under_tail_color":"white","nape_color":"brown","belly_color":"white","wing_shape":"rounded-wings","size":"small_(5_-_9_in)","shape":"perching-like","back_pattern":"solid","tail_pattern":"solid","belly_pattern":"solid","primary_color":"brown","leg_color":"black","bill_color":"black","crown_color":"brown","wing_pattern":"solid"}
\end{Verbatim}

\paragraph{ASAP.}
\begin{Verbatim}[fontsize=\footnotesize,breaklines=true,breakanywhere=true]
Read the restaurant review and classify sentiment toward each of the 18 aspects listed in the example output. Use one of four labels: positive, negative, neutral, or not_mentioned. Return exactly one JSON object with all fields in the listed order. Do not include explanations or any text outside the JSON object.

Illustrative review:
The restaurant is next to the subway in a downtown shopping mall, and the entrance is clearly signposted. We waited nearly an hour, and the staff were rude. Once seated, the food arrived quickly. The prices were high, but the generous portions made the meal good value. The decoration was ordinary. The room was noisy and the seats were cramped, although the tables and floor were spotless. The food was delicious, but its presentation was unattractive. I would still recommend the dishes.

Example output:
{"Location#Transportation":"positive","Location#Downtown":"positive","Location#Easy_to_find":"positive","Service#Queue":"negative","Service#Hospitality":"negative","Service#Parking":"not_mentioned","Service#Timely":"positive","Price#Level":"negative","Price#Cost_effective":"positive","Price#Discount":"not_mentioned","Ambience#Decoration":"neutral","Ambience#Noise":"negative","Ambience#Space":"negative","Ambience#Sanitary":"positive","Food#Portion":"positive","Food#Taste":"positive","Food#Appearance":"negative","Food#Recommend":"positive"}
\end{Verbatim}

\end{document}